\documentclass[lettersize,journal,review]{IEEEtran}
\usepackage{amsmath,amsfonts}
\usepackage{algorithmic}
\usepackage{algorithm}
\usepackage{array}
\usepackage[caption=false,font=normalsize,labelfont=sf,textfont=sf]{subfig}
\usepackage{textcomp}
\usepackage{stfloats}
\usepackage{url}
\usepackage{verbatim}
\usepackage{graphicx}
\usepackage{cite}
\usepackage{lineno}
\usepackage{amsmath,amsfonts,bm}
\usepackage[table]{xcolor}

\usepackage{graphicx}
\usepackage{float}
\usepackage{wrapfig}
\usepackage{stfloats}
\usepackage{afterpage}
\usepackage{rotating}
\usepackage{booktabs}
\usepackage{tabularx}
\usepackage{soul}
\usepackage{microtype}
\usepackage{duckuments}
\usepackage{booktabs}
\usepackage{multirow}
\usepackage{makecell}

\usepackage{url}
\usepackage{hyperref}
\definecolor{headergray}{HTML}{B0B3B2}
\definecolor{rowgray1}{HTML}{F2F2F2} % Very light (HPR)
\definecolor{rowgray2}{HTML}{E5E5E5} % Light (HPRO/Neuvis)
\definecolor{rowgray3}{HTML}{D4D4D4} % Original Gray (Ours)

\begin{document}
% \linenumbers

\title{{\scshape VisNet}: Projective Geometry-View Fusion for Point Cloud Visibility}

\author{
Leiheng QIN, Wanqiu LEI, Adrian GARCIA, Maks OVSJANIKOV, Amal Dev PARAKKAT
% IEEE Publication Technology,~\IEEEmembership{Staff,~IEEE,}
%         % <-this % stops a space
\thanks{Leiheng QIN, Wanqiu LEI, and Amal Dev PARAKKAT are with LTCI-Télécom Paris, Institut Polytechnique de Paris, France}
\thanks{Adrian GARCIA and Maks OVSJANIKOV are with LIX-École Polytechnique, Institut Polytechnique de Paris, France}
% \thanks{This paper was produced by the IEEE Publication Technology Group. They are in Piscataway, NJ.}% <-this % stops a space
% \thanks{Manuscript received April 19, 2021; revised August 16, 2021.}
}

% The paper headers
\markboth{}%
{Shell \MakeLowercase{\textit{et al.}}: A Sample Article Using IEEEtran.cls for IEEE Journals}

\IEEEpubid{}
% 0000--0000/00\$00.00~\copyright~2021 IEEE}
% Remember, if you use this you must call \IEEEpubidadjcol in the second
% column for its text to clear the IEEEpubid mark.

\maketitle

\begin{abstract}
Per-point visibility prediction from raw point clouds requires reasoning about both 3D geometry and view-dependent occlusion. Existing learning-based approaches primarily infer visibility from geometric representations conditioned on viewing direction, without explicitly modeling occlusion interactions between points that become locally coupled after projection into the view plane. We introduce \textit{projective geometry-view fusion}, which combines 3D geometric context with explicit occlusion reasoning over projected point neighborhoods. {\scshape VisNet} implements this idea by constructing a view-dependent graph over projected neighborhoods and reasoning about possible occlusion through local message passing. The resulting view-specific representations are then fused with 3D geometric features through cross-cue interactions and neighborhood-level information exchange on the same projected graph. {\scshape VisNet} achieves state-of-the-art performance on sparse, noisy, and out-of-distribution point clouds, improving accuracy by 1.4-3.4\% and mIoU by 3.0-6.9\% over prior methods across 1k-32k inputs. 
\end{abstract}


\section{Introduction}
\IEEEPARstart{P}{oint} cloud visibility refers to determining the subset of points observable from a given viewpoint. It is a critical prerequisite for downstream tasks, including surface reconstruction, view-dependent rendering, and geometric processing. Unlike meshes or solid models, however, raw point clouds consist of discrete collections of points without explicit connectivity between them. This makes point cloud visibility more challenging, as a viewing ray can pass through gaps between sample points, even when the points collectively represent a continuous opaque surface.

\begin{figure*}
\centering
\includegraphics[width=\linewidth]{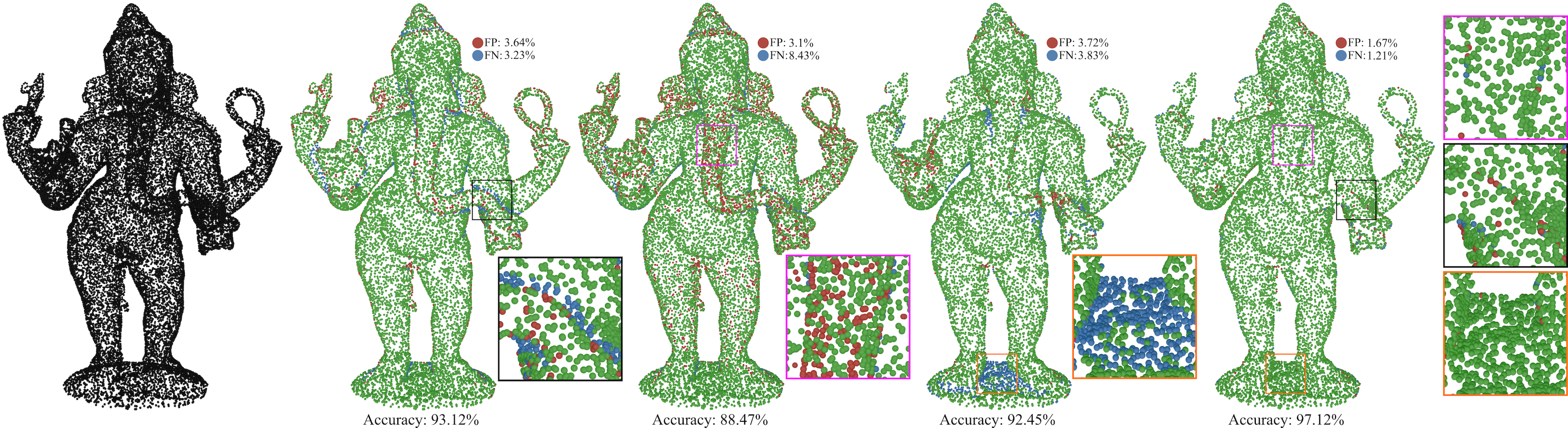}
  \caption{Comparison of point cloud visibility methods on an unoriented, non-uniform, out-of-distribution input (left). Results of HPR \cite{Katz2007HiddenPointRemoval}, HPRO \cite{katz2025hpro}, Neural Visibility \cite{sa25}, and our {\scshape VisNet}. Our approach demonstrates superior accuracy, with significantly lower false-negative (FN) and false-positive (FP) rates, and better handling of complex cases, including thin structures, stacked surfaces, and sharp edge transitions.}
  \label{fig:teaser}
\end{figure*}

Existing approaches address this ambiguity in different ways. A straightforward strategy is to first reconstruct a surface from the point cloud and then compute visibility based on the reconstructed geometry. However, surface reconstruction is itself an ill-posed problem \cite{berger2017survey,sulzer2024survey}, and errors in the reconstructed surface can directly affect the resulting visibility estimates. It also introduces substantial computational overhead (see Table~\ref{tab:recon} for a detailed breakdown of the runtime and visibility accuracy of this reconstruction-based pipeline). Geometric methods such as Hidden Point Removal (HPR) \cite{Katz2007HiddenPointRemoval} avoid explicit reconstruction, but their performance is sensitive to sampling density, non-uniformity, and complex geometry. More recently, learning-based approaches such as NeuVis \cite{sa25} predict visibility directly from raw points, offering greater robustness to these challenges. However, they primarily rely on 3D geometric representations conditioned on viewing direction, leaving projection-induced point interactions implicit. Figure~\ref{fig:teaser} illustrates these challenges on an unoriented, non-uniform, out-of-distribution point cloud, where thin structures, stacked surfaces, and sharp transitions lead to frequent visibility errors.

% an intermediate surface and then perform visibility testing on the reconstructed geometry. However, surface reconstruction is itself an ill-posed problem \cite{berger2017survey,sulzer2024survey}, and reconstruction errors can directly propagate to visibility estimations. Geometric operators such as Hidden Point Removal (HPR) \cite{Katz2007HiddenPointRemoval} avoid explicit reconstruction, but can be sensitive to sampling density, non-uniformity, and complex geometry. More recently, learning-based approaches such as NeuVis \cite{sa25} improve robustness by predicting visibility directly from raw points, but primarily infer it from 3D geometric representations conditioned on viewing direction, leaving projection-induced point interactions implicit.

The key difficulty is that the relational structure required for visibility computation is not necessarily captured by local neighborhoods encoded in standard 3D representations. Instead, occlusion is determined along the camera viewing direction rather than by Euclidean proximity: points on different parts of a shape can project to the same local region, where nearer samples may collectively indicate a foreground surface that occludes farther samples. As a result, representations built primarily around local 3D neighborhoods may miss interactions that are most relevant for visibility. Projection provides a different, view-dependent neighborhood structure that brings these potentially occluding and occluded samples into direct interaction, exposing their relative depth and local spatial arrangement available for visibility reasoning.

% The key difficulty is that the relational structure relevant to visibility is different from the locality encoded by standard 3D representations. Occlusion is determined along the camera viewing direction rather than by Euclidean proximity in 3D: points lying on different parts of a shape can project to the same local image region, where nearer samples collectively indicate a foreground surface that may occlude farther samples. Because such points can be distant in 3D, representations organized purely around local 3D neighborhoods may fail to capture the interactions most relevant to visibility. Projection provides a different, view-dependent neighborhood structure that brings these potentially occluding and occluded samples into direct interaction, exposing their relative depth and local spatial arrangement for visibility reasoning.

To address this representation mismatch, we introduce \textit{projective geometry-view fusion}, which complements 3D geometric representations with a view-dependent relational representation induced by projection. We implement this idea in {\scshape VisNet}, where points are projected into the camera's view plane, and the graph is constructed from neighborhoods in the resulting projected space. This produces a view-dependent graph that groups points with nearby projections, including points that may be distant in 3D but compete for visibility along similar viewing directions. Message passing over this graph learns view-specific representations from their projected positions, relative depth, and viewing cues. These representations are then fused with 3D geometric features via pointwise cross-cue interactions, followed by neighborhood-level information exchange on the same projected graph. In this way, the projection-induced neighborhoods support both occlusion reasoning and the propagation of fused geometry-view information.

We validate {\scshape VisNet} on ShapeNet~\cite{chang2015shapenet} across varying point densities and noise levels, as well as on out-of-distribution data from the ABC dataset~\cite{koch2019abc}, and real-world scans. Across these settings, {\scshape VisNet} consistently outperforms geometric visibility operators (HPR and HPRO \cite{Katz2007HiddenPointRemoval,katz2025hpro}) and the recent learning-based baseline NeuVis \cite{sa25}, with particularly strong gains under challenging sparse inputs. 
% Furthermore, the improvement extends beyond visibility classification; replacing NeuVis predictions with {\scshape VisNet} while keeping the downstream reconstruction pipeline unchanged reduces Chamfer distance by 43.4-54.8\% across input sizes ranging from 2k to 32k points. These results show that explicitly modeling projection-induced occlusion relationships improves not only visibility prediction, but also downstream geometric reconstruction.

\begin{table}[t]
    \caption{Accuracy and time of Visibility estimation via surface reconstruction. Geometric or learning-based methods reconstruct the surface, on which point visibility is estimated.
    % We report visibility accuracy (higher is better) and runtime in seconds (reconstruction + visibility inference) across 2k--32k inputs. Reconstruction dominates the computational cost. But it's unable to consistently generate accurate visibility estimates, particularly for sparse inputs. These results highlight the limitations of relying on an intermediate reconstructed surface for point visibility estimation. We also put the direct prediction with {\scshape VisNet} as a reference.
    }
    \label{tab:recon}
    % \vspace{-0.6em}
    \centering

    \setlength{\tabcolsep}{4pt}
    \renewcommand{\arraystretch}{1.1}

    \resizebox{\columnwidth}{!}{%
        \begin{tabular}{lcccccccc}
            \rowcolor{headergray}
            Method
            & 2K  & Time (s)
            & 8K  & Time (s)
            & 16K & Time (s)
            & 32K & Time (s) \\

            \textbf{Screened Poisson \cite{kazhdan2013screened}}
            & 0.75 & $4.2 + 0.008$
            & 0.82 & $8.1 + 0.012$
            & 0.84 & $12.1 + 0.018$
            & 0.86 & $22.5 + 0.028$ \\

            \textbf{iPSR \cite{ipsr}}
            & 0.82 & $43.5 + 0.070$
            & 0.87 & $64.3 + 0.010$
            & 0.90 & $83.0 + 0.017$
            & 0.92 & $117.4 + 0.030$ \\

            \textbf{BallMerge \cite{parakkat2024ballmerge}}
            & 0.70 & $0.13 + 0.005$
            & 0.74 & $0.52 + 0.009$
            & 0.73 & $1.11 + 0.016$
            & 0.74 & $2.32 + 0.030$ \\

            \textbf{StEik \cite{yang2023steik}}
            & 0.87 & $390.7 + 0.390$
            & 0.92 & $392.1 + 0.420$
            & 0.92 & $397.4 + 0.440$
            & 0.93 & $394.8 + 0.440$ \\

            \textbf{HotSpot \cite{zimo2025hotspot}}
            & 0.72 & $266.9 + 0.057$
            & 0.92 & $270.2 + 0.094$
            & 0.93 & $281.8 + 0.099$
            & 0.94 & $282.6 + 0.104$ \\

            \rowcolor{rowgray3}
            \textbf{\scshape VisNet}
            & 0.97 & 0.04
            & 0.98 & 0.06
            & 0.98 & 0.08
            & 0.98 & 0.09
        \end{tabular}%
    }
\end{table}

In summary, our main contributions are:
\begin{itemize}
    \item \textit{Projection-induced visibility reasoning.}
    We identify a mismatch between local 3D point relationships and the view-dependent relational structure required for visibility reasoning.
    {\scshape VisNet} addresses this mismatch by constructing a view-dependent graph from projected neighborhoods, allowing points that are distant in 3D but potentially coupled through occlusion to directly exchange information.

    \item \textit{Projective geometry-view fusion.}
    We introduce a learning formulation that combines 3D geometric context with view-specific relational representations induced by projection. The same projected neighborhood structure supports both occlusion reasoning and subsequent interactions between geometry-view features.
\end{itemize}

\section{Related Work}

\paragraph{Point-cloud representation learning}
Learning directly from raw point clouds requires representations that are permutation invariant while preserving geometric structure.
Early approaches converted point clouds into regular volumetric representations~\cite{maturana2015voxnet}, while PointNet~\cite{Qi2017PointNet} introduced direct learning on unordered point sets and PointNet++~\cite{Qi2017PointNet++} further incorporated hierarchical local neighborhoods.
Subsequent methods explored graph-based operators such as DGCNN~\cite{Wang2019DGCNN}, continuous convolutions such as KPConv~\cite{Thomas2019KPConv}, and sparse spatial representations including sparse convolutions~\cite{choy20194d} and O-CNN~\cite{wang2017ocnn}.
With the emergence of Transformer architecture~\cite{vaswani2017attention}, point-based attention models further improved local and long-range interaction~\cite{zhao2021point,wu2022point,lai2022stratified}, while alternative architectures explored MLP-based processing~\cite{ma2022rethinking}, umbrella structures~\cite{ran2022surface}, curve-based representations~\cite{xiang2021walk}, and self-supervised learning~\cite{zha2024lcm}.
Recent scalable architectures, such as PointNeXt~\cite{qian2022pointnext} and Point Transformer V3~\cite{wu2024pointtransformerv3}, further improve point-cloud representation learning.

Despite their architectural differences, these methods primarily organize feature extraction according to 3D geometric structure, which does not directly capture the camera-dependent relational structure required for visibility reasoning.

\paragraph{View-dependent and projection-based reasoning}
Recent geometric message-passing studies show that neighborhood structure plays an important role in determining how information is exchanged in geometric networks~\cite{sverdlov2025expressive,lippmann2025beyond}. For visibility reasoning, however, the relevant relationships are determined not solely by 3D geometry but also by the camera viewpoint. This motivates the use of projection to capture view-dependent interaction between points. In the literature, Pittaluga et al.~\cite{pittaluga2019revealing} rasterize SfM points into sparse multi-channel 2D representations for view synthesis, and Vis2Mesh~\cite{song2021vis2mesh} predicts visibility from projected virtual views using a 2D depth-completion network. In both cases, projection primarily serves as a way to transform 3D observations into 
% In these methods, projection primarily transforms 3D observations into 
image-space representations, where interactions are modeled implicitly by 2D convolutional networks.

However, {\scshape VisNet} differs in how it uses projection.
Rather than treating the projected point cloud as a rasterized 2D signal, {\scshape VisNet} directly constructs a graph over the original points, with edges determined by proximity in the projected view plane.
Projection, therefore, determines which points directly exchange information during message passing.

\paragraph{Point-cloud visibility estimation}
Visibility estimation is a fundamental task in computer graphics, particularly for rendering and hidden-surface removal~\cite{sutherland1974characterization,cohen2003survey}.
For raw point clouds, one strategy is to approximate points using finite-support primitives and apply depth-buffering techniques~\cite{guennebaud2004deferred,rusinkiewicz2000qsplat,zwicker2001surface}, while another is to reconstruct an intermediate surface~\cite{kazhdan2013screened,parakkat2024ballmerge,ipsr} and evaluate visibility on the reconstructed geometry. However, surface reconstruction is an ill-posed problem~\cite{berger2017survey,sulzer2024survey}, and reconstruction errors can propagate into the resulting visibility estimates.

At the same time, dedicated point-set methods avoid explicit reconstruction. The most prominent such method, Hidden Point Removal (HPR)~\cite{Katz2007HiddenPointRemoval}, identifies visible points through a viewpoint-dependent transformation and convex-hull construction, with subsequent extensions addressing noisy and incomplete data~\cite{mehra2010visibility}, theoretical analysis~\cite{katz2015visibility}, efficiency~\cite{e2012efficient}, and differentiability~\cite{katz2025hpro}.
However, such geometric methods remain sensitive to sampling characteristics and complex local geometry.

Recent learning-based approach NeuVis~\cite{sa25} provides an alternative by performing
% es provide an alternative. NeuVis~\cite{sa25} performs 
direct per-point visibility prediction using a 3D geometric representation conditioned on viewing direction, but its point interactions remain primarily organized by the underlying 3D representation, with viewpoint information serving as a conditioning signal.
Our method bridges this gap by explicitly modeling projection-induced point interactions through a view-dependent graph over projected neighborhoods and integrating the resulting view-specific representation with 3D geometric context through projective geometry-view fusion.

\begin{figure*}
  \centering
  \includegraphics[width=\linewidth]{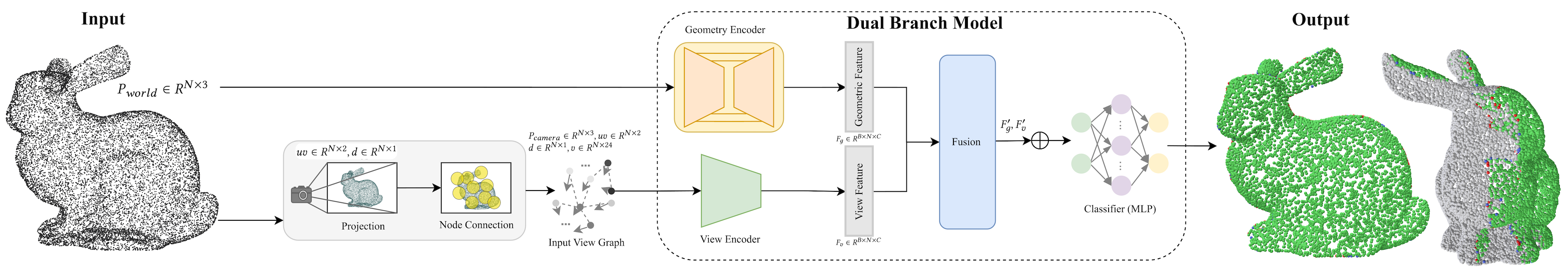}
  \caption{Detailed pipeline of the {\scshape Visnet} framework.}
  % The pipeline starts with a Projection stage where raw points are mapped to 2D image coordinates ($uv$) and depth ($d$) to construct a View Graph. The core network employs a Dual-Branch design: the geometry encoder extracts intrinsic surface features ($F_g$) from world coordinates, while the camera view encoder that reasons about occlusion using the view graph and view-space inputs ($P_camera$, $uv$, $d$, $v'$, $n$), where $v'$ is the directional embeddings of view direction, $n$ is optional normal information to capture view-dependent occlusion cues ($F_v$). Finally, the extracted geometric ($F_g$) and view ($F_v$) features are fused and fed into a lightweight MLP to produce the visibility probability map.} }%\textcolor{red}{@Maks, can you please help us pick one of these two options?}}
  \label{fig:architecture}
\end{figure*}

\section{Method}

Given a point cloud $\mathcal{P}=\{\mathbf{p}_i\}_{i=1}^{N}$ and a calibrated camera $\Pi=(K,R,\mathbf{t})$, our goal is to predict the subset of points visible from the camera. A point is considered visible if no part of the surface blocks the line segment connecting it to the camera center. Since the underlying surface is unknown, however, we must infer visibility from the discrete point samples alone. This requires jointly reasoning about both the geometric structure of the point cloud and the spatial relationships induced by the camera.

Our overall architecture is shown in Figure~\ref{fig:architecture}. 
% VisNet addresses this problem through \emph as shown in Figure~\ref{fig:architecture}.
It constructs a \emph{projected neighborhood graph} that connects points with nearby view-plane projections, making projection-induced point interactions explicit. The view branch uses this graph to learn view-specific representations through local message passing (Section~\ref{sec:view_branch}). 
The cross-cue fusion module then combines these representations with the 3D geometric context provided by the geometry branch (Section~\ref{sec:geometry_branch}) via point-wise cross-cue interactions, followed by neighborhood-level information exchange over the same projected neighborhoods (Section~\ref{sec:cross_cue_fusion}). The classifier produces per-point visibility predictions (Section~\ref{sec:visibility_prediction}). 

\subsection{Projection-Induced Visibility Reasoning}
\label{sec:view_branch}
We model projection-induced point interactions using a directed projected neighborhood graph, where the proximity of points in the projected view plane determines candidate interactions, and relative depth determines the direction of information exchange.
% Image-plane proximity determines candidate interactions, while relative depth specifies the direction of information exchange.

\paragraph{Constructing the projected neighborhood graph}
Each input point corresponds to a graph node. To define its projected neighborhood, we transform the point into camera coordinates and project it onto the view plane:
\begin{equation}
    \mathbf{q}_i=R\mathbf{p}_i+\mathbf{t},
    \qquad
    s_i\begin{bmatrix}u_i\\v_i\\1\end{bmatrix}
    =K\mathbf{q}_i,
    \qquad
    \mathbf{u}_i=(u_i,v_i).
    \label{eq:projection}
\end{equation}
Here, $\mathbf{u}_i$ denotes the view-plane projection, $s_i$ is the homogeneous scale factor, and $d_i=|(\mathbf{q}_i)_z|$ denotes the depth.
To construct the projected neighborhood graph, we represent each input point as a node and connect it to its $k$ ($k=20$) nearest neighbors using Euclidean distance between their view-plane projections $\mathbf{u}_i$. This point-based construction preserves explicit point-level interactions
% Defining neighborhoods directly over the projected points preserves a point-level representation 
without requiring a rasterized intermediate image.

We then orient the edges based on the relative depth from the camera and remove duplicate directed edges. This orientation allows potential background points to receive information from potential foreground points. The resulting direction graph is $\mathcal{G}_{\Pi}=(\mathcal{V},\mathcal{E}_{\Pi})$, with incoming neighborhoods defined as
\begin{equation}
    \mathcal{N}^{\mathrm{in}}_{\Pi}(i)
    =\{j\mid(j\rightarrow i)\in\mathcal{E}_{\Pi}\}.
    \label{eq:incoming_neighborhood}
\end{equation}
For each point $i$, $\mathcal{N}^{\mathrm{in}}_{\Pi}(i)$ therefore specifies the set of source points whose information can be aggregated when updating its representation. The directed edges encode potential occlusion interactions, while the network learns how the connected points contribute to the visibility prediction. We use the directed graph as the default for its accuracy--efficiency trade-off, evaluated in the directed and undirected ablation (see Section ~\ref{para:directed_vs_undirected}).

% We orient the edge from the nearer point to the farther point and remove duplicate directed edges. This allows potential background points to receive information from potential foreground points. The resulting graph is $\mathcal{G}_{\Pi}=(\mathcal{V},\mathcal{E}_{\Pi})$, with incoming neighborhoods
% \begin{equation}
%     \mathcal{N}^{\mathrm{in}}_{\Pi}(i)
%     =\{j\mid(j\rightarrow i)\in\mathcal{E}_{\Pi}\}.
%     \label{eq:incoming_neighborhood}
% \end{equation}
% This neighborhood defines the sources of information aggregated when updating the representation of point $i$. The edges specify potential occlusion interactions; the network learns how the connected points contribute to the visibility prediction. We use the directed graph as the default for its accuracy--efficiency trade-off, evaluated in the directed and undirected ablation. \textcolor{red}{need to add the reference to the section later}.

\paragraph{Representing view-dependent evidence}
We define $\mathbf{r}_i=\mathbf{q}_i/\|\mathbf{q}_i\|_2$ as the unit viewing direction from the camera center toward point $i$.
To help the network model high-frequency variations in visibility with respect to viewing direction, we encode $\mathbf{r}_i$ using a multi-frequency sinusoidal mapping~\cite{mildenhall2020nerf}:

% \begin{equation}
%     \gamma(\mathbf{r}_i)
%     =\bigl[
%     \sin(2^0\pi\mathbf{r}_i)\Vert\cos(2^0\pi\mathbf{r}_i)
%     \Vert\cdots\Vert
%     \sin(2^{L_\gamma-1}\pi\mathbf{r}_i)
%     \Vert\cos(2^{L_\gamma-1}\pi\mathbf{r}_i)
%     \bigr].
%     \label{eq:directional_encoding}
% \end{equation}

\begin{multline}
    \gamma(\mathbf{r}_i) = \bigl[ \sin(2^0\pi\mathbf{r}_i) \mathbin{\Vert} \cos(2^0\pi\mathbf{r}_i) \mathbin{\Vert} \cdots \\
    \cdots \mathbin{\Vert} \sin(2^{L_\gamma-1}\pi\mathbf{r}_i) \mathbin{\Vert} \cos(2^{L_\gamma-1}\pi\mathbf{r}_i) \bigr].
    \label{eq:directional_encoding}
\end{multline}
Here, $[\cdot \Vert \cdot]$ denotes feature concatenation. We use $L_\gamma=4$, yielding a 24-dimensional encoding and a 30-dimensional node input:
\begin{equation}
    \mathbf{x}^{\mathrm{view}}_i
    =[\mathbf{q}_i\Vert d_i\Vert\mathbf{u}_i\Vert\gamma(\mathbf{r}_i)]
    \in\mathbb{R}^{30}.
    \label{eq:view_input}
\end{equation}
These node inputs provide information about the spatial arrangement of the projected points and their viewing directions for the subsequent message-passing layers.

\paragraph{Learning view-specific representations}
We process these inputs using $L_g$ GENConv-based message-passing blocks~\cite{li2023deepergcn} to learn view-representations on the projected neighborhood graph $\mathcal{G}_{\Pi}$:
\begin{equation}
\begin{aligned}
    \mathbf{h}^{(0)}_i
    &=W_{\mathrm{in}}\mathbf{x}^{\mathrm{view}}_i+\mathbf{b}_{\mathrm{in}}
      \in\mathbb{R}^{d_h},\\
    \mathbf{h}^{(\ell)}_i
    &=\mathcal{B}_{\ell}\!\left(
        \mathbf{h}^{(\ell-1)}_i,
        \{\mathbf{h}^{(\ell-1)}_j:j\in\mathcal{N}^{\mathrm{in}}_{\Pi}(i)\}
    \right),\; \ell=1,\ldots,L_g.
\end{aligned}
\label{eq:view_message_passing}
\end{equation}
Here, $\mathbf{h}i^{(\ell)}$ denotes the representation of point $i$ after the $\ell$-th message-passing block, and $\mathcal{B}_{\ell}$ denotes the corresponding GENConv-based block with hidden dimension $d_h$. Each block aggregates incoming features and updates the $d_h$-dimensional node representation through residual connections, normalization, and a feed-forward transformation. This propagates evidence about projected positions, depths, and viewing directions along the graph. By stacking multiple blocks, view-dependent information propagates along multi-hop paths in the directed graph, extending each point's context beyond its immediate projected neighbors.

Different message-passing layers provide access to different neighborhood ranges: early layers aggregate features from directly connected neighbors, while later layers receive information propagated along longer paths. To make these intermediate representations available to the view output, we concatenate the outputs of all blocks and apply a learned projection, using concatenation-based layer aggregation~\cite{xu2018jumping}: 
\begin{equation}
    \mathbf{f}^{\mathrm{view}}_i
    =\phi_{\mathrm{agg}}\!\left(
        [\mathbf{h}^{(1)}_i\Vert\cdots\Vert\mathbf{h}^{(L_g)}_i]
    \right)
    \in\mathbb{R}^{d_v}.
    \label{eq:view_features}
\end{equation}
The resulting view-specific representation summarizes potential occlusion information over projected neighborhoods.

\subsection{3D Geometric Context Encoding}
\label{sec:geometry_branch}

The geometry branch provides 3D geometric context to complement the view-specific representations learned over projected neighborhoods. A projected neighborhood can contain points from different surfaces, and view-plane proximity alone does not establish whether the foreground samples form a surface that blocks the target point. Local surface structure and broader shape context can help resolve this ambiguity, particularly when sampling is sparse. We therefore extract geometric features independently of the camera. Following NeuVis~\cite{sa25}'s setting, we employ O-CNN~\cite{wang2017ocnn} as the geometric backbone, allowing improvements to be attributed primarily to \textit{projection-induced reasoning} and \textit{projective geometry-view fusion} rather than to a stronger 3D encoder: \begin{equation}
    \mathbf{f}^{\mathrm{geom}}_i
    = E_{\mathrm{geom}}(\mathcal{P})_i
    \in \mathbb{R}^{d_g}.
    \label{eq:geometry_features}
\end{equation}
These features describe the point cloud's geometry without conditioning on the camera. They can therefore be reused across viewpoints for an unchanged point cloud. These features complement the camera-dependent evidence from the view branch and are subsequently integrated through projective geometry-view fusion.

\subsection{Projective Geometry-View Fusion}
\label{sec:cross_cue_fusion}

The two branches process information in complementary ways: the geometry branch encodes 3D geometric context, while the view branch aggregates view-specific features over projected neighborhoods. Our cross-cue fusion module integrates them at two levels. Point-wise cross-cue interaction first combines the features for each point. Neighborhood-level information exchange then propagates the fused features across the projected neighborhood graph, enabling visibility predictions to leverage geometric context from potential occluders as well as from the target point itself.

\paragraph{Point-wise cross-cue interaction.}
We first project the geometric and view-dependent features in a common $d_f$-dimensional feature space:
\begin{equation}
    \mathbf{h}^{\mathrm{geom}}_i=\phi_g(\mathbf{f}^{\mathrm{geom}}_i),
    \qquad
    \mathbf{h}^{\mathrm{view}}_i=\phi_v(\mathbf{f}^{\mathrm{view}}_i),
    \label{eq:feature_projections}
\end{equation}
where $\phi_g:\mathbb{R}^{d_g}\rightarrow\mathbb{R}^{d_f}$ and $\phi_v:\mathbb{R}^{d_v}\rightarrow\mathbb{R}^{d_f}$ are MLP projections. We then compute a channel-wise gate from both cues and use it to modulate a geometric update to the view feature:
\begin{equation}
\begin{aligned}
    \boldsymbol{\alpha}_i
    &=\sigma\!\left(
        \phi_{\mathrm{gate}}
        ([\mathbf{h}^{\mathrm{view}}_i\Vert\mathbf{h}^{\mathrm{geom}}_i])
    \right),\\
    \mathbf{h}^{\mathrm{fuse}}_i
    &=\mathbf{h}^{\mathrm{view}}_i
      +\boldsymbol{\alpha}_i\odot\mathbf{h}^{\mathrm{geom}}_i.
\end{aligned}
\label{eq:gated_update}
\end{equation}
Here $\phi_{\mathrm{gate}}:\mathbb{R}^{2d_f}\rightarrow\mathbb{R}^{d_f}$ is an MLP, $\sigma$ is the sigmoid function, and $\odot$ denotes element-wise multiplication. We also include a direct path from the geometry feature when computing the point-wise fused representation:
\begin{equation}
    \bar{\mathbf{h}}_i
    =\phi_{\mathrm{fuse}}
      ([\mathbf{h}^{\mathrm{fuse}}_i\Vert\mathbf{h}^{\mathrm{geom}}_i])
    \in\mathbb{R}^{d_f},
    \label{eq:pointwise_fusion}
\end{equation}
where $\phi_{\mathrm{fuse}}:\mathbb{R}^{2d_f}\rightarrow\mathbb{R}^{d_f}$ is an MLP. This direct path allows the fusion MLP to access the geometric feature independently of the gate values in the residual update. 

\paragraph{Neighborhood-level information exchange.}
Point-wise fusion incorporates geometry into each node's representation, but does not itself exchange these updated features between nodes. We therefore apply a local Point Transformer layer~\cite{zhao2021pointtransformer} over the same projected neighborhood graph:
\begin{equation}
    \mathbf{f}^{\mathrm{joint}}_i
    =\mathcal{T}\!\left(
        \bar{\mathbf{h}}_i,\mathbf{p}_i,
        \{(\bar{\mathbf{h}}_j,\mathbf{p}_j):
           j\in\mathcal{N}^{\mathrm{in}}_{\Pi}(i)\}
    \right)
    \in\mathbb{R}^{d_f}.
    \label{eq:joint_features}
\end{equation}
The operator computes local attention from the fused features and relative 3D positions using the same graph $\mathcal{G}_{\Pi}$. The earlier view-branch updates process view-dependent evidence, and this stage exchanges representations that also contain 3D geometric context. It produces the joint features used to predict visibility.

\subsection{Visibility Prediction and Training}
\label{sec:visibility_prediction}

The joint representation is mapped to a scalar visibility logit by a classifier MLP with widths $d_f\rightarrow128\rightarrow64\rightarrow1$, converting the joint representation into a visibility probability:
\begin{equation}
    z_i=\phi_{\mathrm{cls}}(\mathbf{f}^{\mathrm{joint}}_i),
    \qquad
    \hat{p}_i=\sigma(z_i).
    \label{eq:visibility_prediction}
\end{equation}
LayerNorm and ReLU follow each hidden linear layer. Finally, we obtain binary visibility predictions by thresholding $\hat{p}_i$ at $0.5$.

We train the network using binary cross-entropy loss applied to the predicted visibility logits.

\section{Dataset Preparation}
We construct our dataset from 37,995 raw ShapeNet meshes~\cite{chang2015shapenet}, which are preprocessed to remove topological artifacts, including degenerate faces, duplicate vertices, and inconsistent normals. During training, surface points are randomly sampled from these clean meshes at varying resolutions ($1\text{k}$, $2\text{k}$, $8\text{k}$, $16\text{k}$ and $32\text{k}$). Camera poses are drawn from a uniform distribution over a viewing hemisphere centered at the object. Each object is annotated from $24$ calibrated viewpoints, with ground-truth visibility labels obtained via GPU-accelerated ray casting. To simulate real-world scans, we apply online geometric augmentations during dataset generation, including random rotations, scaling, and point dropout. Specifically, we split the dataset into 30,396 models for training, and allocate 3,799 each for validation and testing. In total, the dataset contains 911,880 point-view visibility labels.

\begin{table}[t]
\caption{Visibility prediction on ShapeNet~\cite{chang2015shapenet} at varying point densities. }
\centering

\resizebox{\linewidth}{!}{
\setlength{\tabcolsep}{4pt}
\renewcommand{\arraystretch}{0.9}
\begin{tabular}{l|ccccccc}
% \rowcolor{headergray}
% \textbf{Method} & \textbf{Accuracy} & \textbf{Visible IoU} & \textbf{Occluded IoU} & \textbf{mIoU} & \textbf{F1 (Visible)} & \textbf{Macro-F1} & \textbf{Balanced Accuracy} \\ \midrule

\rowcolor{headergray}
\multirow{2}{*}{\textbf{Method}}
& \textbf{Accuracy}
& \multicolumn{2}{c}{\textbf{IoU}}
& \textbf{mIoU}
& \textbf{F1}
& \textbf{Macro-F1}
& \makecell{\textbf{Balanced}\\\textbf{Accuracy}} \\

\cline{3-4}\cline{6-6}

\rowcolor{headergray}
&
&
\textbf{Visible}
&
\textbf{Occluded}
&
&
\textbf{Visible}
&
& \\

\midrule

% --- 1k Set ---
\cellcolor{rowgray1}HPR (1k)    & 84.6    & 62.52 & 79.22 & 70.87 & 76.94 & 82.67 & 84.45 \\
\cellcolor{rowgray2}HPRO (1k)   & 75.5    & 48.98 & 67.91 & 58.44 & 65.76 & 73.32 & 75.90 \\
\cellcolor{rowgray2}NeuVis (1k) & 94.7 & 84.05 & 92.65 & 88.35 & 91.33 & 93.76 & 93.74 \\
\rowcolor{rowgray3}\textbf{Ours (1k)} & \textbf{96.2} & \textbf{88.07} & \textbf{94.71} & \textbf{91.39} & \textbf{93.66} & \textbf{95.47} & \textbf{94.97} \\ \midrule

% --- 2k Set ---
\cellcolor{rowgray1}HPR (2k)    & 88.1 & 67.38 & 84.14 & 75.76 & 80.51 & 85.95 & 86.11 \\
\cellcolor{rowgray2}HPRO (2k)   & 79.5 & 51.18 & 69.25 & 60.21 & 67.71 & 74.77 & 77.71 \\
\cellcolor{rowgray2}NeuVis (2k) & 93.3 & 80.47 & 90.69 & 85.58 & 89.18 & 92.15 & 92.69 \\
\rowcolor{rowgray3}\textbf{Ours (2k)} & \textbf{96.7} & \textbf{89.57} & \textbf{95.44} & \textbf{92.50} & \textbf{94.50} & \textbf{96.08} & \textbf{95.56} \\ \midrule

% --- 8k Set ---
\cellcolor{rowgray1}HPR (8k)    & 91.5 & 74.69 & 88.67 & 81.68 & 85.51 & 89.75 & 89.01 \\
\cellcolor{rowgray2}HPRO (8k)   & 83.7 & 57.75 & 79.58 & 68.66 & 73.21 & 80.92 & 80.62 \\
\cellcolor{rowgray2}NeuVis (8k) & 96.0 & 87.29 & 94.26 & 90.77 & 93.21 & 95.13 & 95.14 \\
\rowcolor{rowgray3}\textbf{Ours (8k)} & \textbf{97.4} & \textbf{91.49} & \textbf{96.27} & \textbf{93.88} & \textbf{95.56} & \textbf{96.83} & \textbf{96.51} \\ \midrule

% --- 16k Set ---
\cellcolor{rowgray1}HPR (16k)    & 92.4 & 78.53 & 90.00 & 84.27 & 87.97 & 91.36 & 91.39 \\
\cellcolor{rowgray2}HPRO (16k)   & 85.1 & 58.72 & 81.81 & 70.26 & 73.99 & 81.99 & 80.50 \\
\cellcolor{rowgray2}NeuVis (16k) & 96.4 & 88.33 & 94.74 & 91.53 & 93.80 & 95.55 & 95.50 \\
\rowcolor{rowgray3}\textbf{Ours (16k)} & \textbf{97.8} & \textbf{92.94} & \textbf{96.88} & \textbf{94.91} & \textbf{96.34} & \textbf{97.38} & \textbf{97.22} \\ \midrule

% --- 32k Set ---
\cellcolor{rowgray1}HPR (32k)    & 93.7 & 81.47 & 91.86 & 86.67 & 89.79 & 92.77 & 91.96 \\
\cellcolor{rowgray2}HPRO (32k)   & 85.4 & 55.69 & 82.30 & 69.00 & 71.54 & 80.92 & 78.30 \\
\cellcolor{rowgray2}NeuVis (32k) & 96.5 & 88.53 & 94.87 & 91.70 & 93.92 & 95.64 & 95.47 \\
\rowcolor{rowgray3}\textbf{Ours (32k)} & \textbf{98.0} & \textbf{93.73} & \textbf{97.22} & \textbf{95.48} & \textbf{96.76} & \textbf{97.68} & \textbf{97.61} \\ \bottomrule
\end{tabular}
\label{tab:visibility_metrics}}
\end{table}

\begin{table*}[b]
\caption{Accuracy comparison on ShapeNet~\cite{chang2015shapenet} across input densities (1k--32k points). Higher is better; best results are highlighted in bold. }
% We report mean and per-category visibility accuracy (higher is better), with the best results at each density highlighted in bold. {\scshape VisNet} achieves the highest accuracy across all 18 categories at every evaluated density, outperforming HPR, HPRO, and NeuVis. Across all evaluated densities, the improvement over NeuVis ranges from 1.4 to 3.4 percentage points, with the largest gain occurring at 2k points, demonstrating consistent gains across object categories and sampling densities.}
% We report the mean accuracy and per-category accuracy for each method. Visnet demonstrates superior performance across all sampling densities compared to baseline approaches. \textit{Please refer to the digital version and zoom in for detailed per-category values.}}
% \vspace{-0.6em}
\centering
\small
\resizebox{\linewidth}{!}
{% % This forces the table to column width
\begin{tabular}{l|c|cccccccccccccccccc}
% l|c|* {18}{X}}
\rowcolor{headergray} 
\centering
\textbf{Category} & \textbf{Mean} & \scriptsize {Airplane} & \scriptsize {Bag} & \scriptsize {Bathtub} & \scriptsize {Bed} & \scriptsize {Bench} & \scriptsize {Bottle} & \scriptsize {Cabinet} & \scriptsize {Car} & \scriptsize {Chair} & \scriptsize {Display} & \scriptsize {Lamp} & \scriptsize {Speaker} & \scriptsize {Pillow} & \scriptsize {Rifle} & \scriptsize {Sofa} & \scriptsize {Table} & \scriptsize {Phone} & \scriptsize {Ship} \\ \midrule

% --- 1k Set ---
\cellcolor{rowgray1}HPR (1k) & 84.6 & 82.2 & 87.8 & 84.2 & 82.1 & 77.7 & 91.9 & 86.7 & 86.6 & 83.6 & 85.9 & 83.1 & 90.6 & 94.1 & 86.3 & 89.2 & 81.8 & 91.0 & 86.8 \\
\cellcolor{rowgray2}HPRO (1k) & 75.5 & 75.8 & 78.2 & 76.3 & 72.6 & 70.3 & 85.1 & 75.7 & 77.9 & 75.2 & 73.9 & 77.1 & 78.9 & 84.2 & 79.1 & 77.9 & 71.2 & 75.2 & 79.4 \\
\cellcolor{rowgray2}NeuVis (1k) & 94.7 & 93.2 & 95.2 & 95.0 & 93.8 & 90.6 & 96.6 & 98.4 & 94.7 & 93.9 & 96.4 & 91.5 & 97.5 & 96.5 & 93.2 & 97.2 & 95.6 & 98.3 & 93.4 \\
\rowcolor{rowgray3} \textbf{Ours (1k)} & \textbf{96.2} & \textbf{95.0} & \textbf{96.5} & \textbf{96.9} & \textbf{95.7} & \textbf{92.8} & \textbf{97.2} & \textbf{98.8} & \textbf{95.4} & \textbf{96.0} & \textbf{97.9} & \textbf{93.9} & \textbf{98.1} & \textbf{97.1} & \textbf{94.5} & \textbf{97.8} & \textbf{97.3} & \textbf{98.6} & \textbf{95.0} \\
\midrule

% --- 2k Set ---
\cellcolor{rowgray1}HPR (2k) & 88.1 & 85.1 & 90.5 & 87.0 & 86.9 & 81.8 & 94.2 & 90.4 & 90.4 & 86.6 & 89.7 & 85.3 & 93.6 & 95.7 & 88.4 & 92.4 & 86.3 & 94.7 & 88.6 \\
\cellcolor{rowgray2}HPRO (2k) & 79.5 & 77.2 & 80.6 & 78.6 & 81.8 & 76.0 & 81.5 & 84.0 & 87.2 & 79.1 & 78.7 & 74.4 & 84.1 & 80.1 & 77.8 & 84.5 & 76.6 & 78.6 & 79.7 \\
\cellcolor{rowgray2}Neuvis(2k) & 93.3 & 92.4 & 92.8 & 92.6 & 89.7 & 89.3 & 95.4 & 94.7 & 93.4 & 91.6 & 94.9 & 90.2 & 94.2 & 95.7 & 93.0 & 96.0 & 94.0 & 97.7 & 92.7 \\
\rowcolor{rowgray3} \textbf{Ours (2k)} & \textbf{96.7} & \textbf{95.4} & \textbf{96.9} & \textbf{97.4} & \textbf{96.8} & \textbf{93.4} & \textbf{97.4} & \textbf{99.0} & \textbf{96.2} & \textbf{96.6} & \textbf{98.3} & \textbf{94.5} & \textbf{98.6} & \textbf{97.5} & \textbf{94.8} & \textbf{98.2} & \textbf{97.7} & \textbf{98.9} & \textbf{95.5} \\ \midrule

% --- 8k Set ---
\cellcolor{rowgray1}HPR (8k) & 91.5 & 88.9 & 92.9 & 90.9 & 90.7 & 86.4 & 96.2 & 93.9 & 93.1 & 90.2 & 93.1 & 88.9 & 95.8 & 96.7 & 90.9 & 94.8 & 90.9 & 96.9 & 91.4 \\
\cellcolor{rowgray2}HPRO (8k) & 83.7 & 82.2 & 84.0 & 83.7 & 84.1 & 80.0 & 87.1 & 85.8 & 88.9 & 83.7 & 83.7 & 80.1 & 87.5 & 86.2 & 83.1 & 88.0 & 81.1 & 84.3 & 84.8 \\
\cellcolor{rowgray2}Neuvis(8k) & 96.0 & 94.5 & 96.1 & 96.4 & 95.4 & 92.8 & 97.6 & 98.7 & 95.9 & 95.2 & 97.3 & 93.2 & 98.2 & 97.6 & 95.0 & 98.0 & 96.7 & 98.7 & 95.1 \\
\rowcolor{rowgray3} \textbf{Ours (8k)} & \textbf{97.4} & \textbf{96.1} & \textbf{97.7} & \textbf{97.8} & \textbf{97.4} & \textbf{94.8} & \textbf{98.0} & \textbf{99.0} & \textbf{96.6} & \textbf{97.4} & \textbf{98.4} & \textbf{95.7} & \textbf{98.8} & \textbf{98.1} & \textbf{96.0} & \textbf{98.6} & \textbf{98.2} & \textbf{98.9} & \textbf{96.5} \\
\midrule

% --- 16k Set ---
\cellcolor{rowgray1}HPR (16k) & 92.4 & 89.8 & 93.6 & 92.1 & 91.6 & 87.4 & 96.9 & 95.7 & 93.9 & 90.9 & 93.9 & 89.7 & 96.6 & 97.0 & 91.0 & 95.4 & 92.2 & 97.4 & 91.6 \\
\cellcolor{rowgray2}HPRO (16k) & 85.1 & 83.6 & 87.1 & 85.2 & 84.8 & 81.5 & 88.3 & 86.7 & 89.4 & 85.3 & 85.6 & 81.4 & 88.8 & 88.7 & 83.8 & 89.1 & 82.8 & 86.0 & 86.1 \\
\cellcolor{rowgray2}Neuvis(16k) & 96.4 & 94.8 & 96.8 & 96.8 & 95.9 & 93.4 & 97.9 &{99.0} & 96.3 & 95.7 & 97.6 & 93.6 & 98.4 & 97.9 & 95.3 & 98.2 & 97.0 & 99.0 & 95.5 \\
\rowcolor{rowgray3} \textbf{Ours (16k)} & \textbf{97.8} & \textbf{96.8} & \textbf{97.9} & \textbf{98.2} & \textbf{97.9} & \textbf{95.6} & \textbf{98.3} & \textbf{99.2} & \textbf{97.0} & \textbf{97.9} & \textbf{98.6} & \textbf{96.5} & \textbf{99.0} & \textbf{98.5} & \textbf{96.6} & \textbf{98.8} & \textbf{98.6} & \textbf{99.1} & \textbf{97.2}\\
\midrule

% --- 32k Set ---
\cellcolor{rowgray1}HPR (32k) & 93.7 & 91.9 & 94.7 & 92.8 & 91.8 & 89.3 & 97.0 & 94.1 & 94.0 & 93.5 & 94.9 & 92.4 & 96.4 & 97.6 & 94.1 & 96.2 & 93.1 & 97.2 & 93.8 \\
\cellcolor{rowgray2}HPRO (32k) & 85.4 & 83.0 & 86.1 & 85.6 & 86.6 & 82.3 & 87.0 & 88.4 & 91.1 & 85.8 & 86.4 & 79.6 & 89.1 & 86.2 & 81.6 & 90.0 & 84.1 & 85.5 & 85.1 \\
\cellcolor{rowgray2}Neuvis(32k) & 96.5 & 94.8 & 97.2 & 96.7 & 96.0 & 93.4 & 98.0 & 99.1 & 96.7 & 95.9 & 97.6 & 93.7 & 98.6 & 98.1 & 95.5 & 98.4 & 97.1 & 99.0 & 95.6 \\
\rowcolor{rowgray3} \textbf{Ours (32k)} & \textbf{98.0} & \textbf{97.1} & \textbf{98.4} & \textbf{98.3} & \textbf{98.1} & \textbf{96.0} & \textbf{98.5} & \textbf{99.3} & \textbf{97.4} & \textbf{98.1} & \textbf{98.7} & \textbf{96.9} & \textbf{99.1} & \textbf{98.6} & \textbf{97} & \textbf{98.9} & \textbf{98.7} & \textbf{99.1} & \textbf{97.5} \\\bottomrule
\end{tabular}
}

\label{tab:results}
\end{table*}

\begin{figure*}
    \centering
    \includegraphics[width=\linewidth]{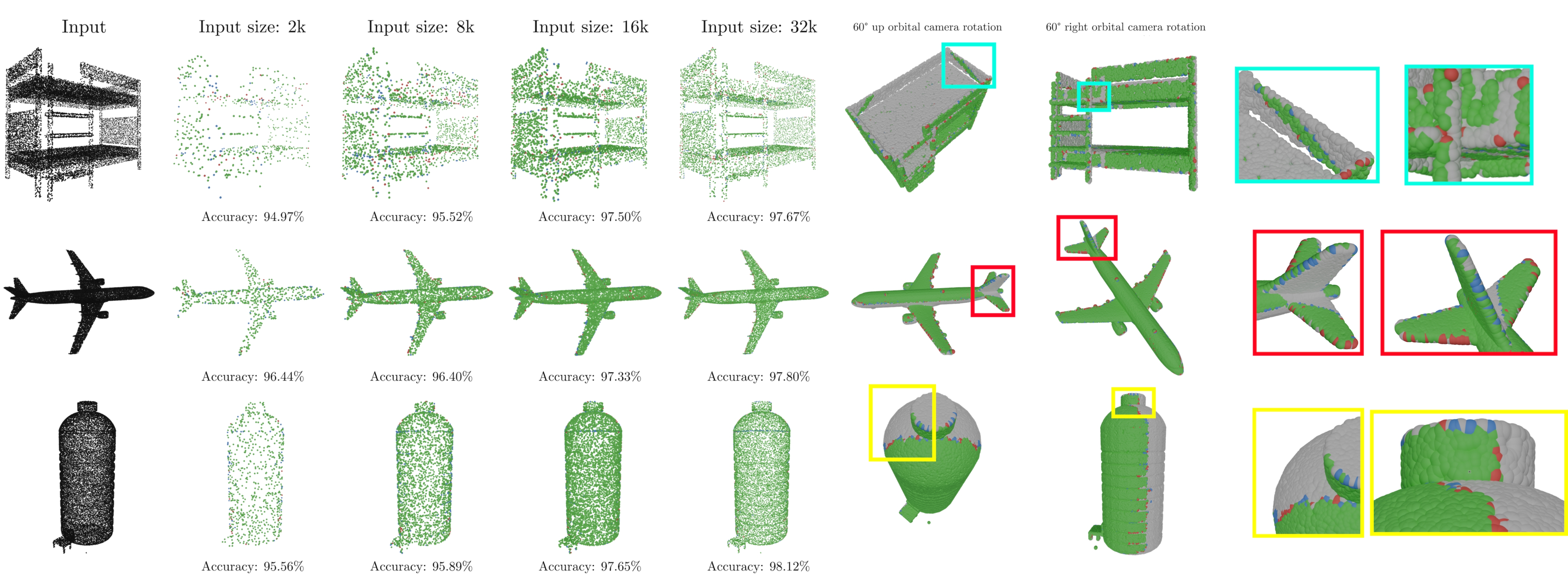}
    \caption{ShapeNet inference at 2k, 8k, 16k, and 32k. Per row (bed,
    airplane, bottle): the reference input point cloud (black), {\scshape VisNet}'s prediction at
    each density (TP green, FP red, FN blue) with accuracy below, $60^{\circ}$
    \emph{up} and \emph{right} orbital views exposing back-side errors, and
    two zoomed insets on fine detail. Accuracy improves monotonically and
    exceeds $97\%$ at 32k for all three objects.}
    \label{fig:shapenet_2k_32k}
\end{figure*}

\begin{figure*}
\centering
    \includegraphics[width=\linewidth]{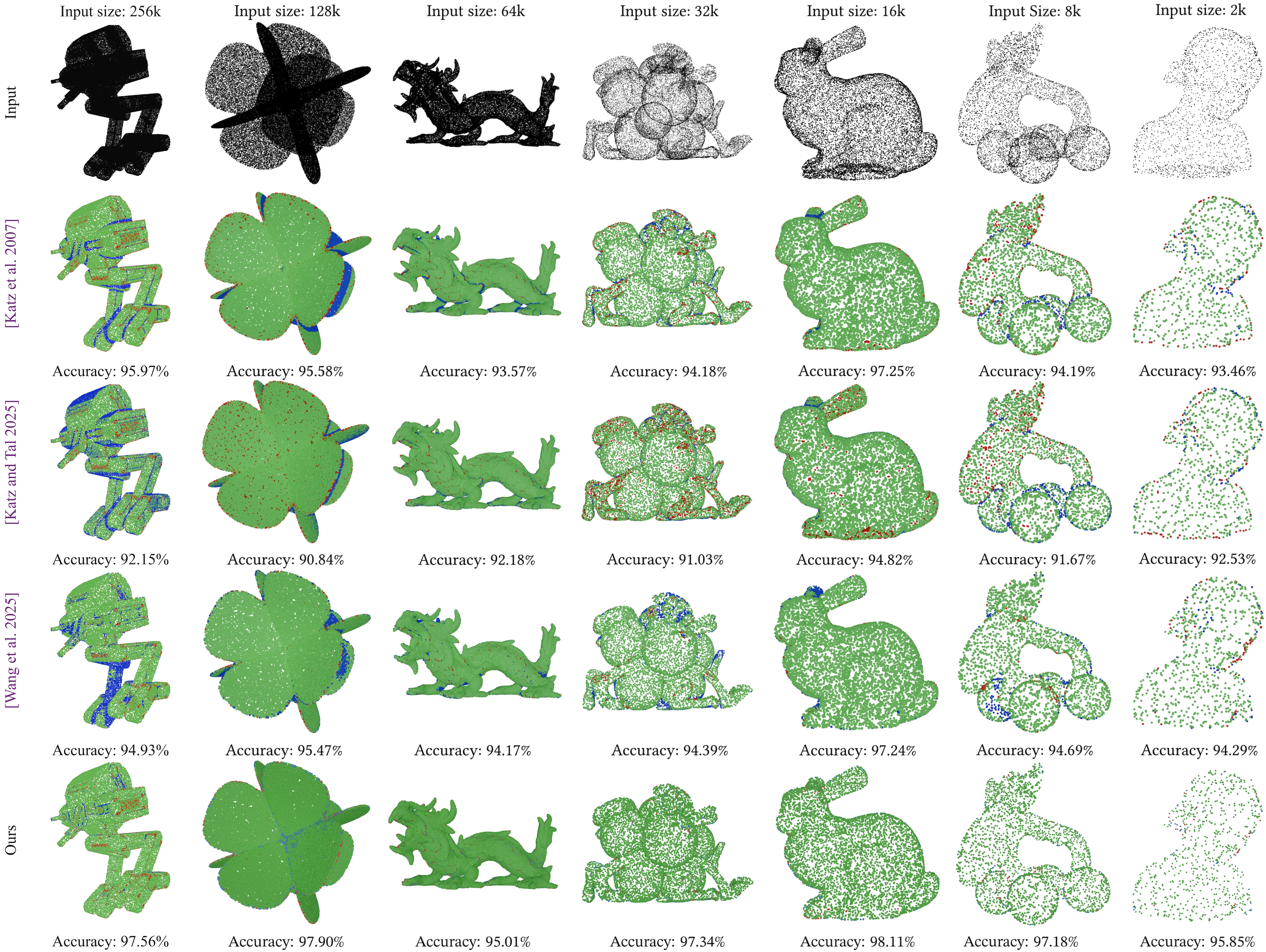}
    \caption{Comparison of point cloud visibility methods across varying densities on out-of-distribution data. We report accuracy (\%) across a wide range of scales (2k–256k). Qualitative results (right) highlight true positives (green), false negatives (blue), and false positives (red), with point sizes increased for clarity.}
    \label{fig:ooddatatest}
\end{figure*}

\section{Results \& Discussion}

% Figure \ref{fig:schertler} and \ref{fig:lidar} show the visibility predicted on real-world point clouds taken from \cite{schertler2017field} and \cite{Choi2016}. Despite the presence of common scanning artifacts such as non-uniform point densities and noise, {\scshape VisNet}could successfully extract a consistent subset of visible points. Please see the supplementary material for additional results on unoriented, non-uniformly sampled points taken from various sources.

We evaluate {\scshape VisNet} from three perspectives: how well our method compares with existing SOTA methods, the contributions of its architectural components, and its generalization to out-of-distribution datasets, varying point cloud densities, and noisy inputs.

\subsection{Comparative Analysis}
We compared {\scshape VisNet} against three baseline methods: the classic Hidden Point Removal (HPR) operator~\cite{Katz2007HiddenPointRemoval}, the optimized HPRO~\cite{katz2025hpro}, and the recent learning-based method NeuVis~\cite{sa25}. {\textit{Note that, to ensure a fair comparison, we retrained \cite{sa25} on our training dataset prior to evaluation.}}

As shown in Table~\ref{tab:visibility_metrics}, {\scshape VisNet} consistently outperforms all baselines across all reported metrics and sampling densities (1k to 32k). At the sparse resolutions of 1k and 2k points, our method achieves accuracies of 96.2\% and 96.7\%, compared with 94.7\% and 93.3\% for NeuVis, respectively. This corresponds to improvements of 1.5 and 3.4 percentage points in accuracy, 3.04 and 6.92 percentage points in mIoU, and 1.23 and 2.87 percentage points in balanced accuracy, respectively. These results highlight {\scshape VisNet}'s effectiveness when sparse surface samples provide limited geometric information for visibility prediction. The per-category results in  Table~\ref{tab:results} further show consistent improvements across object categories. Figure~\ref{fig:shapenet_2k_32k} provides qualitative results on ShapeNet across 2k--32k inputs, with alternative views and close-ups highlighting visibility predictions around fine structures and occlusion boundaries. Qualitatively, Figure~\ref{fig:ooddatatest} illustrates that baseline methods frequently suffer from false positives (red points) on complex topologies, such as the inner loops of the \textit{Dragon}. In contrast, {\scshape VisNet} maintains high fidelity at boundaries, minimizing both false positives and false negatives (red and blue points, respectively).
\newpage

\textcolor{black}{We also compared {\scshape VisNet} against standard visibility baselines on ShapeNet to show that simple depth comparisons alone are insufficient for accurate visibility prediction (Table~\ref{tab:projection_baselines}). We considered point Z-buffering and disk splatting, two projection-based approaches that estimate visibility through depth testing, but differ in how they represent and aggregate point samples. For each point density, the parameters were selected by maximizing pooled micro-averaged validation accuracy and were fixed. As can be seen, point Z-buffering is highly sensitive to sampling density, with mIoU increasing from 26.4\% at 2k points to 57.3\% at 32k points. While disk splatting performed better than Z-buffering, its performance is far below ours.}

\textcolor{black}{To further isolate the role of depth reasoning, we also considered two Gaussian-based, simple non-learned baselines that infer occlusion from the depth relationships between neighboring points. For each target point, the rule aggregates Gaussian-weighted evidence from nearby points that are sufficiently closer to the camera, classifying it as occluded when the sum exceeds a threshold. With the best individually tuned parameters, we tested two versions: one using {\scshape VisNet}'s depth-directed projected kNN graph, and another using simple kNN in the projected space to test whether a simple depth-based rule on the {\scshape VisNet} graph is sufficient.  It achieves 61.5\% mIoU at 2k points and 71.8\% at 32k, compared with 92.5\% and 95.5\% for {\scshape VisNet}. This shows that the candidate graph alone does not explain {\scshape VisNet}’s performance: its learned predictions, using projective evidence and 3D geometric context, provide substantial additional gains.}

\begin{table}[t]
\centering
\caption{Comparison against Projection-based visibility.}
% Entries report point accuracy and mIoU (\%). Point Z-buffering uses a $256\times192$ image and disk splatting uses a $640\times480$ image. The $k=20$ Gaussian rule uses the same depth-directed graph as VisNet.}
\label{tab:projection_baselines}
\setlength{\tabcolsep}{3pt}
\renewcommand{\arraystretch}{1.1}
\resizebox{\linewidth}{!}{%
\begin{tabular}{l|cc|cc|cc|cc}
\rowcolor{headergray}
 & \multicolumn{2}{c}{\textbf{2k}} & \multicolumn{2}{c}{\textbf{8k}} & \multicolumn{2}{c}{\textbf{16k}} & \multicolumn{2}{c}{\textbf{32k}} \\
\rowcolor{headergray}
\textbf{Method} & Acc. & mIoU & Acc. & mIoU & Acc. & mIoU & Acc. & mIoU \\
\midrule
Point Z-buffer (on $256 \times 192$ image) & 42.3 & 26.4 & 57.3 & 39.8 & 65.9 & 48.2 & 74.3 & 57.3 \\
Disk splatting (on $640 \times 480$ image) & 78.3 & 58.4 & 81.2 & 62.9 & 82.7 & 66.2 & 84.1 & 68.6 \\
Gaussian rule (projected $k$NN, $k=50$) & 76.7 & 55.7 & 80.1 & 60.2 & 81.7 & 62.5 & 82.8 & 64.7 \\
Gaussian rule ({\scshape VisNet} graph, $k=20$) & 79.2 & 61.5 & 82.7 & 65.9 & 83.6 & 68.8 & 85.8 & 71.8 \\
\rowcolor{rowgray3}
\textbf{{\scshape VisNet}} & \textbf{96.7} & \textbf{92.5} & \textbf{97.4} & \textbf{93.9} & \textbf{97.8} & \textbf{94.9} & \textbf{98.0} & \textbf{95.5} \\
\bottomrule
\end{tabular}}
\end{table}

% \textcolor{red}{
% In addition to comparing VisNet with existing visibility methods, we evaluate how accurately projection and depth comparisons alone can predict visibility (Table~\ref{tab:projection_baselines}). Point Z-buffering is particularly sensitive to sampling density, with mIoU rising from 26.4\% at 2k points to 57.3\% at 32k. Disk splatting achieves higher mIoU at every density, with the largest advantage at 2k points (58.4\% versus 26.4\%). Of the two Gaussian rules, the one using VisNet's depth-directed projected $k$NN graph ($k=20$) is the strongest fixed baseline across all four densities. This comparison gives the rule and VisNet the same candidate occluders for each target point. The rule sums Gaussian weights from neighbors that are sufficiently far in front of the target and predicts occlusion when the sum reaches a threshold. VisNet learns how to combine evidence from these neighbors with the local 3D surface geometry. On the shared graph, this raises mIoU from 61.5\% to 92.5\% at 2k points and from 71.8\% to 95.5\% at 32k points. These gains show that even with the same candidate occluders, learning to interpret their depth relationships in the context of the surrounding 3D surface yields more accurate visibility predictions than a fixed depth rule.
% }

% Right: Architecture Ablation
\begin{table}[t]

        \caption{Ablation study on the impact of the Geometry branch,
  View branch, and Fusion.}
  \label{tab:ablation}
  \centering
  \resizebox{0.7\linewidth}{!}{%
    \begin{tabular}{l|cccc}
      \rowcolor{headergray}
      \textbf{Method}
      & \textbf{2k}
      & \textbf{8k}
      & \textbf{16k}
      & \textbf{32k} \\
      \midrule

      W/o Fusion module
      & 95.6 & 95.7 & 96.4 & 96.8 \\

      W/o Geometry branch
      & 87.4 & 90.7 & 91.9 & 92.6 \\

      W/o View branch
      & 91.3 & 90.8 & 91.2 & 91.6 \\

      \rowcolor{rowgray3}
      \textbf{\scshape VisNet}
      & \textbf{96.7}
      & \textbf{97.4}
      & \textbf{97.8}
      & \textbf{98.0} \\

      \bottomrule
    \end{tabular}}
\end{table}

\subsection{Ablation Study}
To evaluate the contribution of each component in our architecture, we conducted an ablation study (Table~\ref{tab:ablation}). The core hypothesis of {\scshape VisNet} is that visibility inference requires both 3D geometric context and 2D projective evidence.

\begin{table}
    \caption{Graph direction ablation on ShapeNet.}
    % Dir. and Undir. denote directed and undirected graphs, respectively. All metrics are percentages (higher is better), with the best results at each density in bold. The undirected graph performs best across all metrics at 2k points, while the directed graph achieves higher IoU and F1 scores at 8k--32k points. At 32k, both variants reach 98.0\% accuracy, but the directed graph improves mIoU by 0.69 percentage points, indicating that undirected message passing provides no consistent advantage across sampling densities.}
    \label{tab:graph_direction_metrics}
    % \vspace{-0.6em}
    \centering

    \setlength{\tabcolsep}{3pt}
    \renewcommand{\arraystretch}{1.1}

    \resizebox{\linewidth}{!}{%
        \begin{tabular}{l|cc|cc|cc|cc}
            \rowcolor{headergray}
            & \multicolumn{2}{c}{2K}
            & \multicolumn{2}{c}{8K}
            & \multicolumn{2}{c}{16K}
            & \multicolumn{2}{c}{32K} \\

            \rowcolor{headergray}
            \textbf{Metric} & Dir. & Undir. & Dir. & Undir. & Dir. & Undir. & Dir. & Undir. \\

            {Accuracy}
            & 96.7 & \textbf{97.0}
            & \textbf{97.4} & 97.3
            & 97.8 & \textbf{97.9}
            & \textbf{98.0} & \textbf{98.0} \\

      \rowcolor{rowgray3}      {Visible IoU}
            & 89.57 & \textbf{90.56}
            & \textbf{91.49} & 91.45
            & \textbf{92.94} & 92.64
            & \textbf{93.73} & 92.78 \\

            {Occluded IoU}
            & 95.44 & \textbf{95.86}
            & \textbf{96.27} & 96.21
            & \textbf{96.88} & 96.74
            & \textbf{97.22} & 96.79 \\

     \rowcolor{rowgray3}       {mIoU}
            & 92.50 & \textbf{93.21}
            & \textbf{93.88} & 93.83
            & \textbf{94.91} & 94.69
            & \textbf{95.48} & 94.79 \\

            {F1 (Visible)}
            & 94.50 & \textbf{95.05}
            & \textbf{95.56} & 95.53
            & \textbf{96.34} & 96.18
            & \textbf{96.76} & 96.25 \\

    \rowcolor{rowgray3}        {Macro-F1}
            & 96.08 & \textbf{96.47}
            & \textbf{96.83} & 96.80
            & \textbf{97.38} & 97.26
            & \textbf{97.68} & 97.31 \\

            {Balanced Accuracy}
            & 95.56 & \textbf{96.04}
            & 96.51 & \textbf{96.67}
            & \textbf{97.22} & 97.13
            & \textbf{97.61} & 97.23 \\
            \midrule
        \end{tabular}%
    }
\end{table}

\paragraph{Directed vs. undirected graph}
\label{para:directed_vs_undirected}

We first compare the directed projected neighborhood graph with an undirected variant that allows bidirectional message passing between projected neighbors. As shown in Table~\ref{tab:graph_direction_metrics}, the undirected variant improves all reported metrics at 2k points, including an increase in mIoU from 92.50\% to 93.21\%.
\begin{wrapfigure}{r}{0.65\linewidth}
    \centering
    \includegraphics[width=\linewidth]{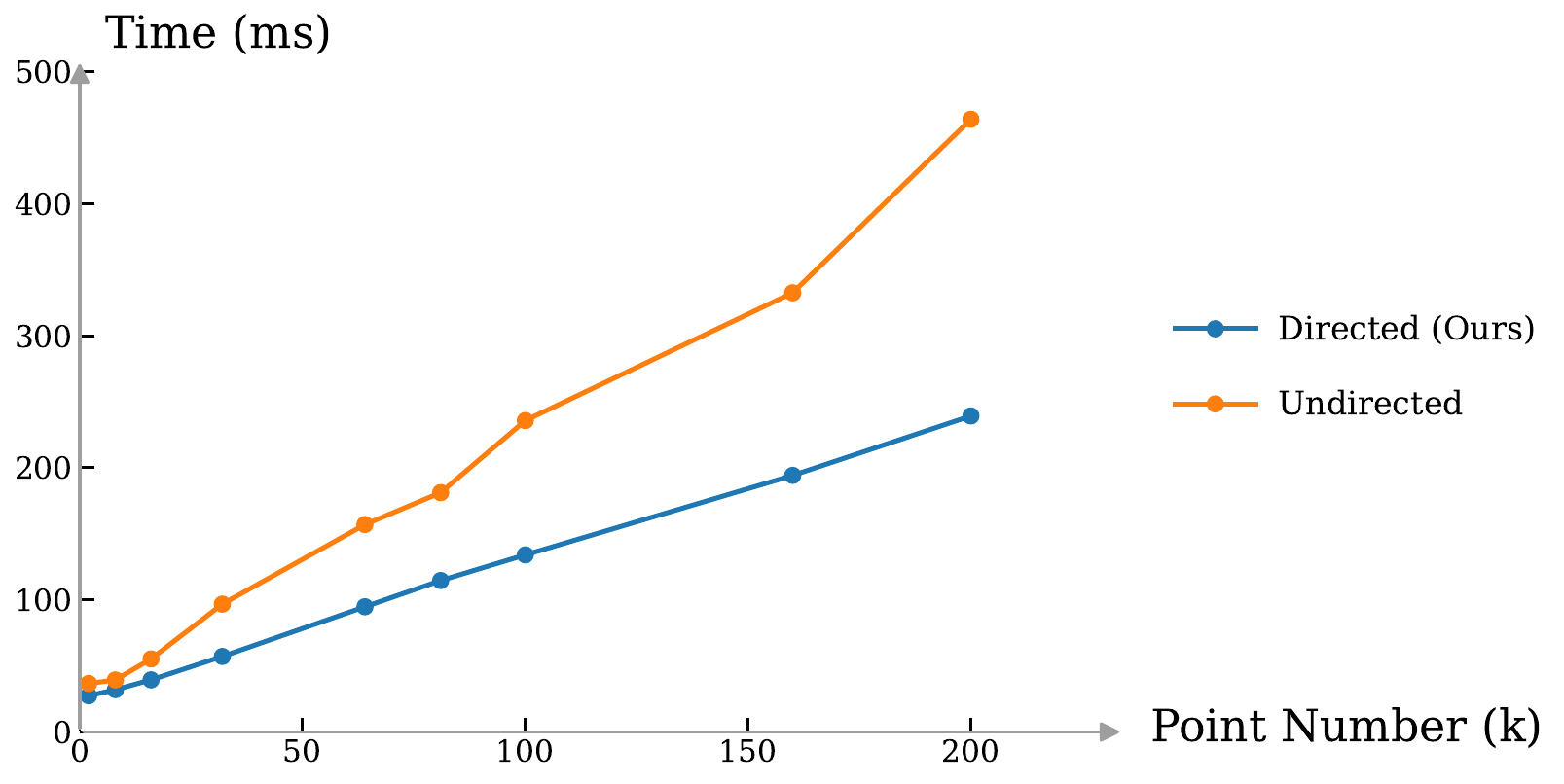}
    \caption{Runtime comparison between the directed and undirected graph variants across different point cloud densities.}
    % The directed formulation consistently requires less inference time, with the efficiency gap becoming more pronounced as the number of input points increases.}
    \label{fig:undirected}
\end{wrapfigure}
However, this improvement is not consistent across
densities: the directed graph achieves higher mIoU, visible F1, and Macro-F1 at 8k, 16k, and 32k points. Averaged over the four densities, the undirected variant increases accuracy from 97.48\% to 97.55\%, a gain of approximately 0.08 percentage points.
Its inference latency is 22.96--69.37\% higher over 2k--32k inputs and 150.82\% higher at 200k points (Figure~\ref{fig:undirected}). Given the weak improvement in predictive performance and the consistently higher inference cost of
undirected graph, we use the directed graph as the default configuration of {\scshape VisNet}.

\paragraph{Projected versus 3D neighborhoods}
\textcolor{black}{To assess the contribution of projected neighbors to visibility estimation, we retrained our architecture by replacing view-plane $k$NN with Euclidean 3D $k$NN. As shown in Table~\ref{tab:knn_ablation}, the results after evaluation on ShapeNet consistently favor view-plane neighborhood selection over 3D neighborhood selection. This supports our hypothesis that connecting points that project close to each other, even when they lie on different surfaces, allows background points to receive depth cues directly from potential occluders, and such relationships may not be captured by their 3D neighborhoods.}

% \textcolor{red}{
% To isolate the contribution of projected neighborhoods, we replace view-plane $k$NN with Euclidean 3D $k$NN and retrain VisNet with the same architecture, depth-based edge orientation rule, and neighborhood size ($k=20$). As shown in Table~\ref{tab:knn_ablation}, selecting neighbors in the view plane improves mIoU at all four densities. The largest gain occurs at 2k points, where mIoU rises from 88.9\% to 92.5\%, and the improvement persists at 32k points (93.2\% to 95.5\%). When the 3D neighbors of a background point all lie on the same rear surface, orienting their edges by depth cannot supply evidence from the foreground surface that blocks it. These results show that projected neighborhoods are more effective than 3D neighborhoods for visibility prediction across all tested densities. By connecting points that project close together even when they lie on different surfaces, projected $k$NN lets a background point receive depth cues directly from a potential occluder that its 3D neighborhood cannot handle.
% }

\begin{figure}[t]
    \centering
    \includegraphics[width=\linewidth]{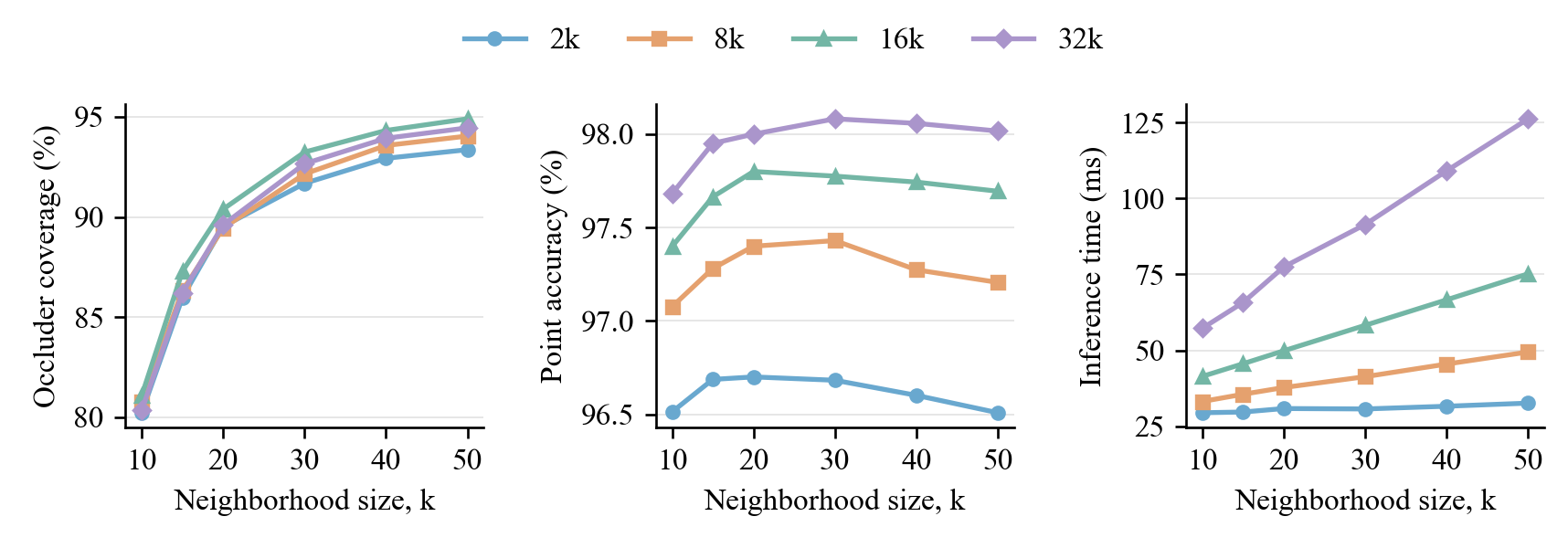}
    \caption{Effect of neighborhood size $k$ at different point cloud densities. From left to right, we report occluder coverage, visibility prediction accuracy, and inference time. }
    \label{fig:neighborhood_size}
\end{figure}

\textcolor{black}{
\paragraph{Occluder coverage and neighborhood size}
Having shown that projected neighborhoods improve visibility prediction, we next tested whether the constructed graph captures the underlying occlusion relationships. For each occluded point, we trace a ray from the camera toward the point and locate its first intersection with the mesh. We define occluder coverage as the fraction of occluded points that have at least one incoming edge from a sample on the surface patch surrounding this intersection. With $k=20$, coverage is about 90\% at each of the four densities (Figure~\ref{fig:neighborhood_size}). At 32k points, increasing $k$ from 20 to 50 raises coverage from 89.6\% to 94.5\%, but point accuracy changes by less than 0.1 percentage points and median inference time per forward pass increases from 77 to 126\,ms. We therefore choose $k=20$ as a trade-off between prediction accuracy and inference time across all four densities.
}

\paragraph{Impact of the Geometry Branch}
{We then study the contribution of the geometry branch by removing the geometry encoder from {\scshape VisNet}. As shown in the ``W/o Geometry branch" row, performance drops significantly across all densities (e.g., from 96.7\% to 87.4\% at 2k). This confirms that local geometric features are essential for visibility prediction, especially when the input point cloud is sparse, as they provide surface-level information such as local neighborhoods and shape structures to resolve ambiguities that the view-graph alone cannot handle.}

\paragraph{Impact of the Fusion Module}
We further evaluated the efficacy of our fusion module by replacing it with simple concatenation. The "W/o Fusion module" setting results in a notable performance degradation across all densities (e.g., from 97.4\% to 95.7\% at 8k). Although the degradation is smaller than that of removing either the geometry branch or view branch, the consistent gap demonstrates that properly integrating geometric and view-dependent features is important, and that simple feature concatenation is insufficient. 

\begin{table}[t]
\centering
\caption{Comparison of different neighborhood construction strategies.}
% \caption{Neighborhood construction on ShapeNet. Both models use the same learnable architecture and depth-directed graphs with $k=20$. Accuracy and mIoU are reported in percent.}
\label{tab:knn_ablation}
\setlength{\tabcolsep}{3pt}
\renewcommand{\arraystretch}{1.1}
\resizebox{0.8\linewidth}{!}{%
\begin{tabular}{l|cc|cc|cc|cc}
\rowcolor{headergray}
 & \multicolumn{2}{c}{\textbf{2k}} & \multicolumn{2}{c}{\textbf{8k}} & \multicolumn{2}{c}{\textbf{16k}} & \multicolumn{2}{c}{\textbf{32k}} \\
\rowcolor{headergray}
\textbf{Neighborhood} & Acc. & mIoU & Acc. & mIoU & Acc. & mIoU & Acc. & mIoU \\
\midrule
3D $k$NN & 95.2 & 88.9 & 96.1 & 91.2 & 96.7 & 92.7 & 96.9 & 93.2 \\
\rowcolor{rowgray3}
\textbf{Projected $k$NN(Ours)} & \textbf{96.7} & \textbf{92.5} & \textbf{97.4} & \textbf{93.9} & \textbf{97.8} & \textbf{94.9} & \textbf{98.0} & \textbf{95.5} \\
\bottomrule
\end{tabular}}
\end{table}

\begin{table}[]
  \centering
  \caption{Ablation study on the feature-channel dimension $C$. }
  % Increasing $C$ from 32 to 64 improves accuracy by 0.9--1.9 percentage points across all input densities, at the cost of increasing the model size from 10.0 MB to 39.9 MB. We therefore use $C=64$ in our final model.}
  \label{tab:ablation_dim}

  \resizebox{0.8\linewidth}{!}{%
    \begin{tabular}{l|cccc}
      \rowcolor{headergray}
      \textbf{Model Setting}
      & \textbf{2k}
      & \textbf{8k}
      & \textbf{16k}
      & \textbf{32k} \\
      \midrule

      Dim $C=32$ (10.0 MB)
      & 94.8 & 95.7 & 96.4 & 97.1 \\

      \rowcolor{rowgray3}
      Dim $C=64$ (39.9 MB)
      & \textbf{96.7}
      & \textbf{97.4}
      & \textbf{97.8}
      & \textbf{98.0} \\

      \bottomrule
    \end{tabular}%
    }
\end{table}

\paragraph{Impact of Channel dimension}
 Table \ref{tab:ablation_dim} compares how the feature dimension $C$ (=32 or =64) affects the trade-off between accuracy and model size.  Increasing C consistently improves performance across all densities, though the model size grows from 10.0MB to 39.9MB: for instance, accuracy increases, indicating that a larger hidden representation better captures occlusion relations and fine-grained geometric cues. To maximize accuracy, we use $C=64$.

\subsection{Robustness Analysis}
% \subsection{\amal{Robustness Analysis}}
Finally, we assess {\scshape VisNet}'s robustness to out-of-distribution data and its scalability to dense point clouds.

\begin{table}[]
 \centering
 \caption{Out-of-distribution accuracy on ABC dataset. }
  % \caption{Accuracy comparison on the out-of-distribution ABC dataset across varying input densities. Higher values indicate better performance. {\scshape VisNet} achieves the highest accuracy at every density, outperforming NeuVis by 1.2--2.6 percentage points and demonstrating strong generalization to unseen object categories.}
  \label{tab:abcacc}

  \resizebox{0.55\linewidth}{!}{%
    \begin{tabular}{l|cccc}
      \rowcolor{headergray}
      \textbf{Method}
      & \textbf{2k}
      & \textbf{8k}
      & \textbf{16k}
      & \textbf{32k} \\
      \midrule

      HPR
      & 90.4 & 93.2 & 93.8 & 92.7 \\

      HPRO
      & 79.5 & 84.2 & 85.7 & 85.4 \\

      NeuVis
      & 92.9 & 95.6 & 95.9 & 96.0 \\

      \rowcolor{rowgray3}
      \textbf{Ours}
      & \textbf{95.5}
      & \textbf{96.8}
      & \textbf{97.4}
      & \textbf{97.7} \\

      \bottomrule
    \end{tabular}%
  }
\end{table}

\begin{figure}[tb]
  \centering
  \includegraphics[width=\linewidth]{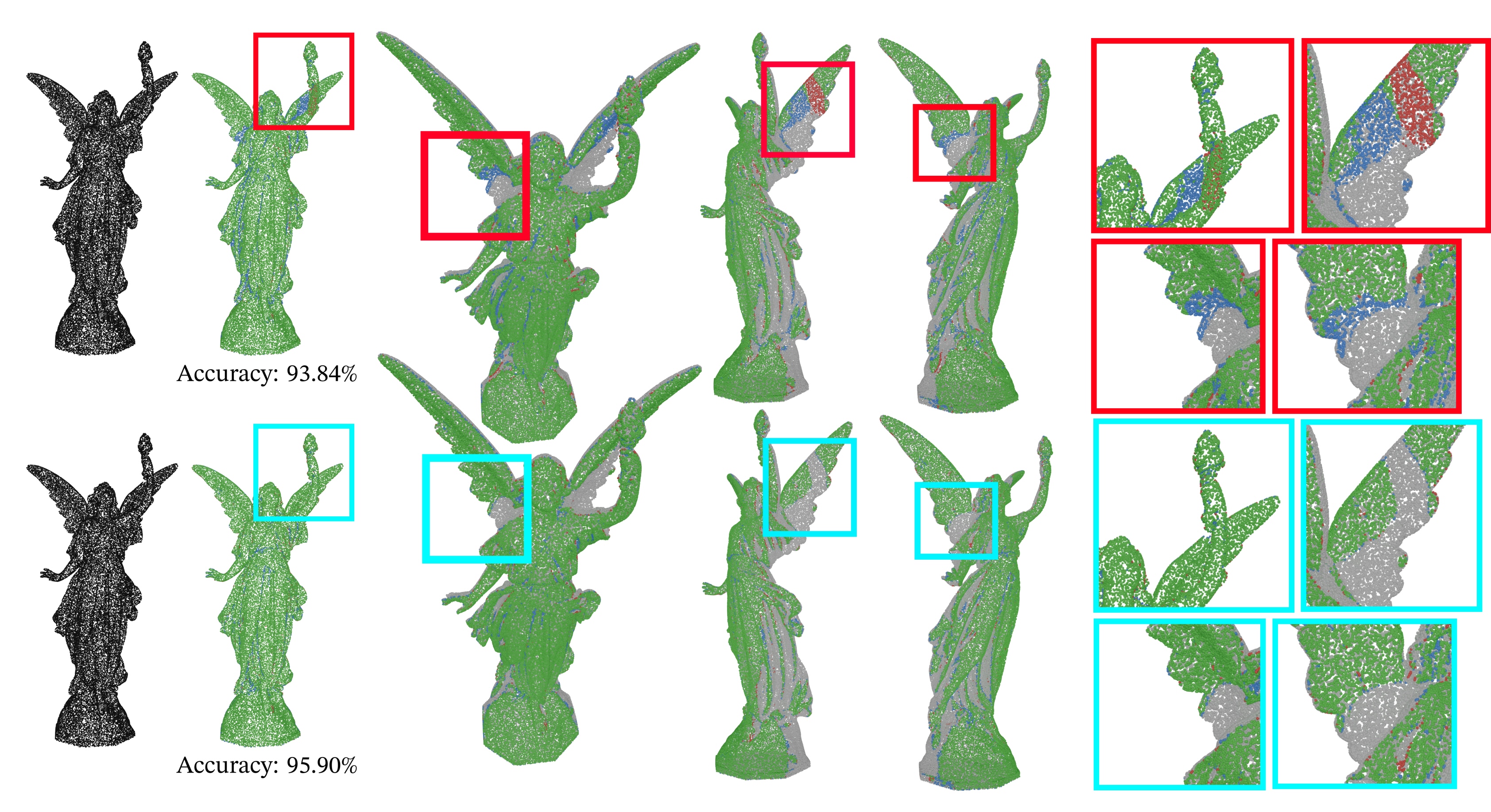}
  \caption{Out-of-distribution comparison on Lucy at 64k point cloud density.
    \textbf{Top:} NeuVis ($93.84\%$ accuracy). \textbf{Bottom:} {\scshape VisNet}
    ($95.90\%$). The matching colored boxes (\textcolor{red}{red} for NeuVis, \textcolor{cyan}{cyan} for {\scshape VisNet}) localize the same regions on
    both rows, so the comparison reflects pointwise differences rather than
    viewpoint differences. {\scshape VisNet} resolves these line-of-sight ambiguities and recovers a near-clean front/back boundary, despite Lucy being far outside the ShapeNet training
    distribution.}
  % {@Maks, can you please help us pick one of these two options?}}
  \label{fig:VisNet_vs_Neuvis}
\end{figure}

\begin{figure}
    \centering
    \includegraphics[width=0.9\linewidth]{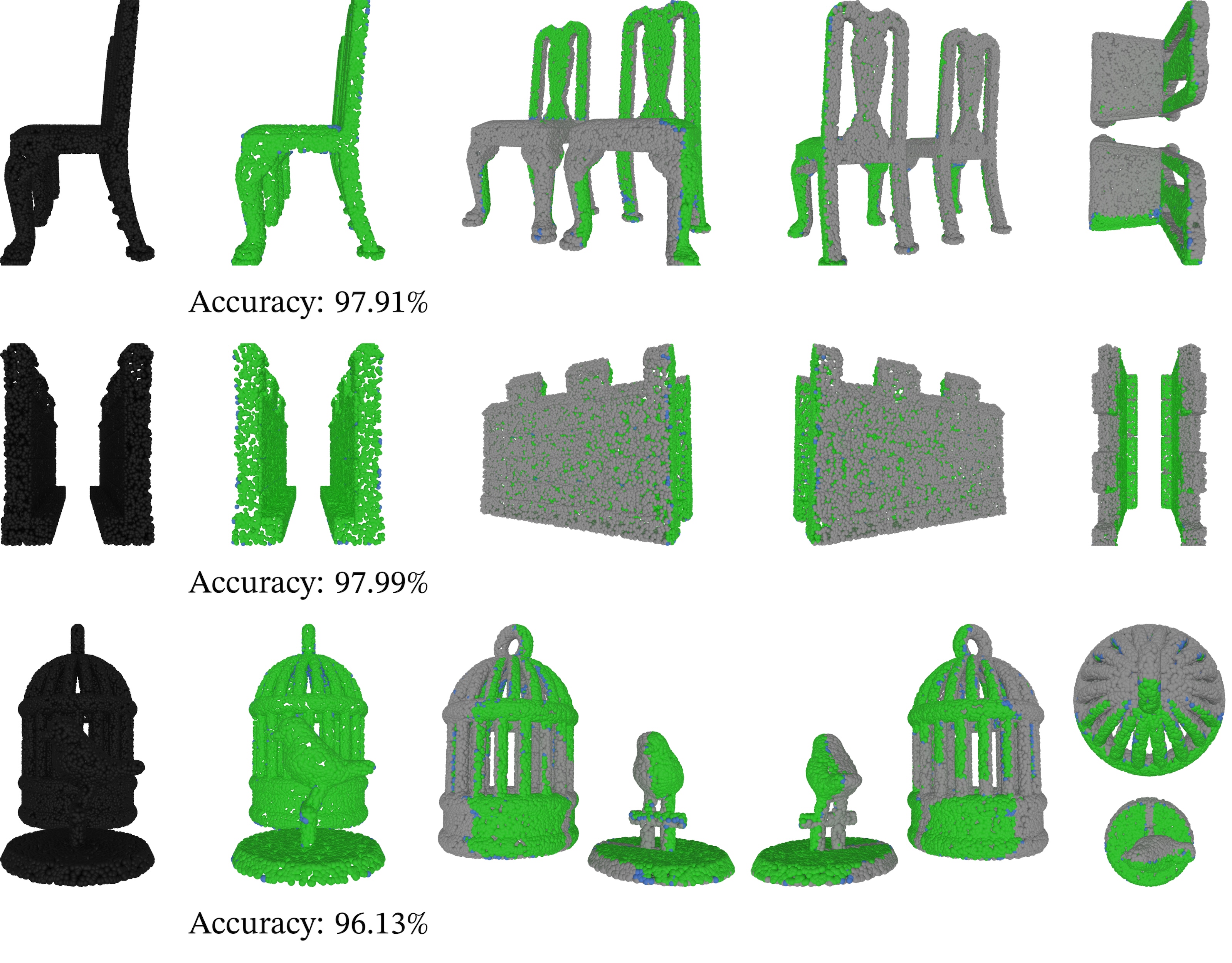}
    \caption{Reconstruction results for multi-object scenes from Thingi10K \cite{Thingi10K}. {\scshape Visnet} maintains consistent performance across varying numbers of objects in the scene, demonstrating that the number of components does not degrade the quality of visibility estimation.}
    \label{fig:MutiModel}
\end{figure}

\paragraph{Out-of-Distribution Performance}
We evaluated the model on the ABC Dataset (Table~\ref{tab:abcacc}), which contains mechanical parts that differ significantly from the training categories. {\scshape VisNet} achieves the highest accuracy across all densities, demonstrating that the model generalizes well rather than overfitting to specific object classes. Figure~\ref{fig:VisNet_vs_Neuvis} further
compares {\scshape VisNet} with NeuVis on the out-of-distribution Lucy model at 64k points, where {\scshape VisNet} produces a cleaner separation between foreground and background regions. Figure~\ref{fig:MutiModel} further presents qualitative results on multi-object scenes from Thingi10K. These scenes contain varying numbers of disconnected components, making visibility estimation more challenging due to inter-object occlusions and complex spatial layouts. {\scshape Visnet} maintains accurate and coherent predictions across these cases, as shown by the high per-scene accuracies of 96.13\%--97.99\%. More qualitative predictions of out-of-distribution input visibility are provided in the supplementary material.
{While NeuVis is a strong baseline and outperforms HPR and HPRO across all densities, {\scshape Visnet} consistently outperforms NeuVis by a consistent gain of 1.2--2.6 percentage points. In addition, {\scshape Visnet} surpasses the non-learning-based HPR method by 3.6--5.1 percentage points, highlighting the effectiveness of our learned geometric-view priors. More qualitative predictions of out-of-distribution input visibility are provided in the supplementary material.}

\begin{figure}
    \centering
    \includegraphics[width=\linewidth]{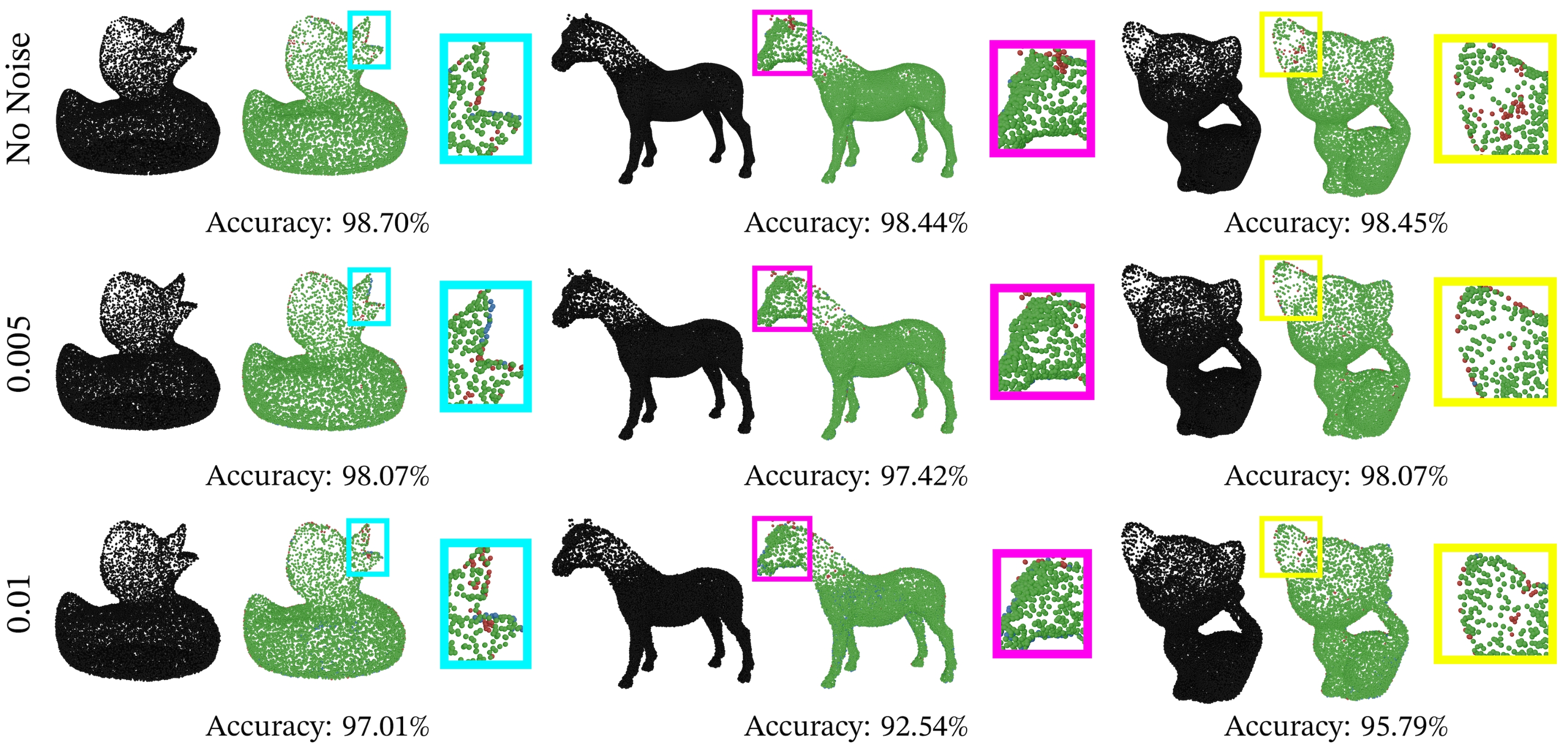}
    \caption{Results of {\scshape Visnet} on a real-world scan simulated using Blensor Noise at 32K density. Accuracy degrades gracefully with increasing perturbation, with the largest drop occurring on the horse, where the thin limbs amplify the effect of per-point displacement noise.}
    \label{fig:real}
\end{figure}

% Left: Noise Evaluation
\begin{table}[t]
        \caption{Accuracy comparison under different noise levels.}
  \label{tab:noise_acc}
  \centering
  \resizebox{\linewidth}{!}{%
    \begin{tabular}{l|ccc|l|ccc}
      \rowcolor{headergray}
      \textbf{Method}
      & \textbf{0\%}
      & \textbf{0.5\%}
      & \textbf{1\%}
      & \textbf{Method}
      & \textbf{0\%}
      & \textbf{0.5\%}
      & \textbf{1\%} \\
      \midrule

      HPR (2k)
      & 88.4 & 87.3 & 86.6
      & HPR (16k)
      & 91.5 & 89.6 & 87.9 \\

      HPRO (2k)
      & 85.5 & 84.4 & 83.0
      & HPRO (16k)
      & 86.4 & 85.0 & 83.9 \\

      NeuVis (2k)
      & 91.4 & 88.9 & 85.1
      & NeuVis (16k)
      & 95.0 & 93.3 & 85.8 \\

      \rowcolor{rowgray3}
      \textbf{Ours (2k)}
      & \textbf{92.6}
      & \textbf{92.3}
      & \textbf{89.1}
      & \textbf{Ours (16k)}
      & \textbf{96.5}
      & \textbf{95.1}
      & \textbf{88.5} \\

      \midrule

      HPR (8k)
      & 90.8 & 89.1 & 87.5
      & HPR (32k)
      & 85.6 & 83.7 & 82.6 \\

      HPRO (8k)
      & 87.7 & 86.1 & 85.6
      & HPRO (32k)
      & 85.2 & 83.2 & 82.6 \\

      NeuVis (8k)
      & 94.2 & 92.5 & 86.5
      & NeuVis (32k)
      & 95.8 & 93.4 & 86.7 \\

      \rowcolor{rowgray3}
      \textbf{Ours (8k)}
      & \textbf{95.3}
      & \textbf{94.3}
      & \textbf{89.3}
      & \textbf{Ours (32k)}
      & \textbf{97.4}
      & \textbf{95.9}
      & \textbf{89.1} \\

      \bottomrule
    \end{tabular}}
\end{table}

\begin{figure*}[t]
    \centering
    \includegraphics[width=\linewidth]{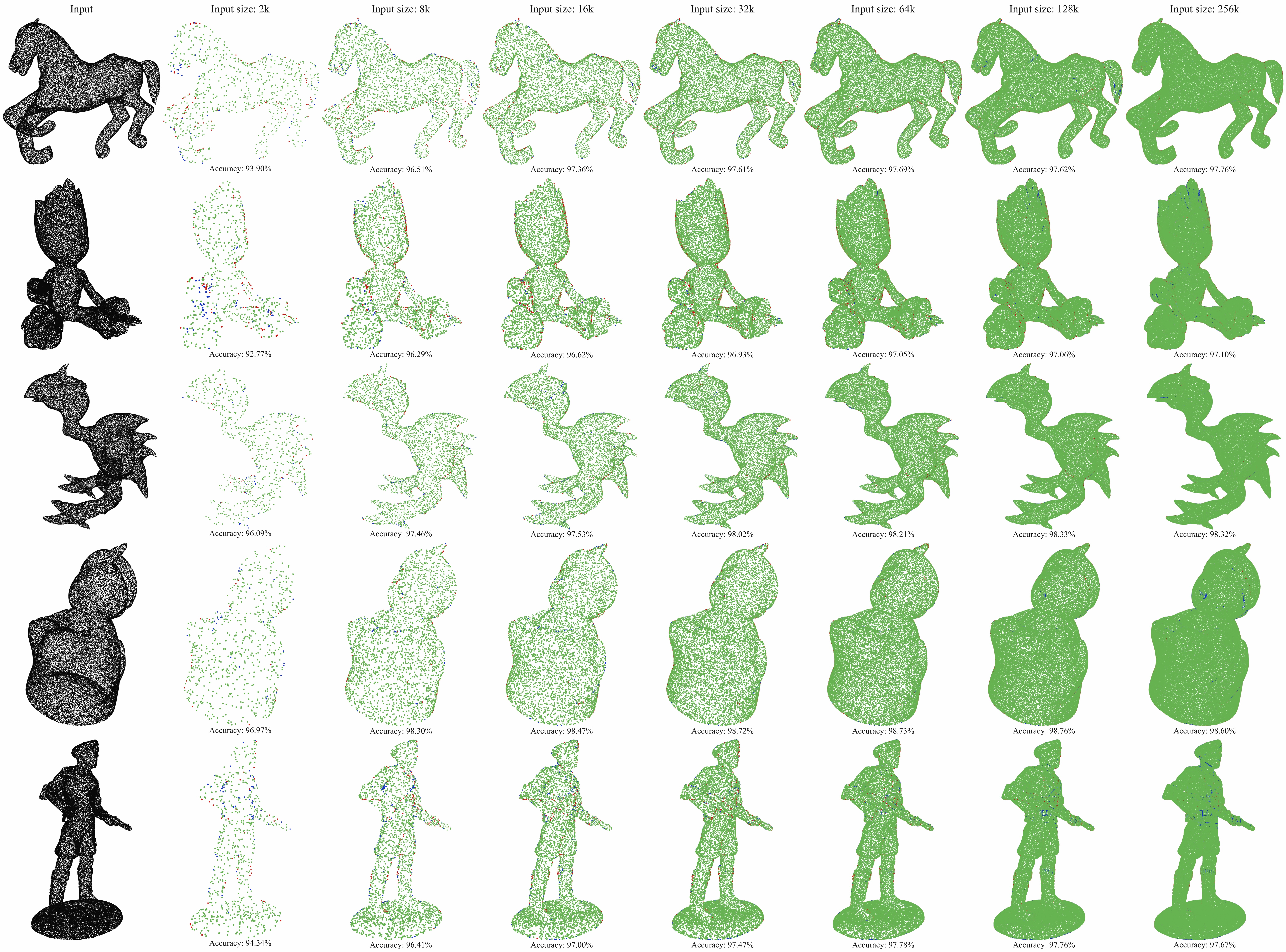}
    \caption{Qualitative results of {\scshape VisNet} on out-of-distribution point clouds
    at varying input densities. Each row shows one object from a fixed
    viewpoint. The leftmost column shows the 64k-point input for reference,
    followed by {\scshape VisNet} predictions at input sizes ranging from 2k to 256k
    points. We report point-wise accuracy (\%) beneath each prediction.
    True positives are shown in green, false positives in red, and false
    negatives in blue.}
    \label{fig:visnet_ood_densities}
\end{figure*}
\begin{figure}
    \centering
    \includegraphics[width=\linewidth]{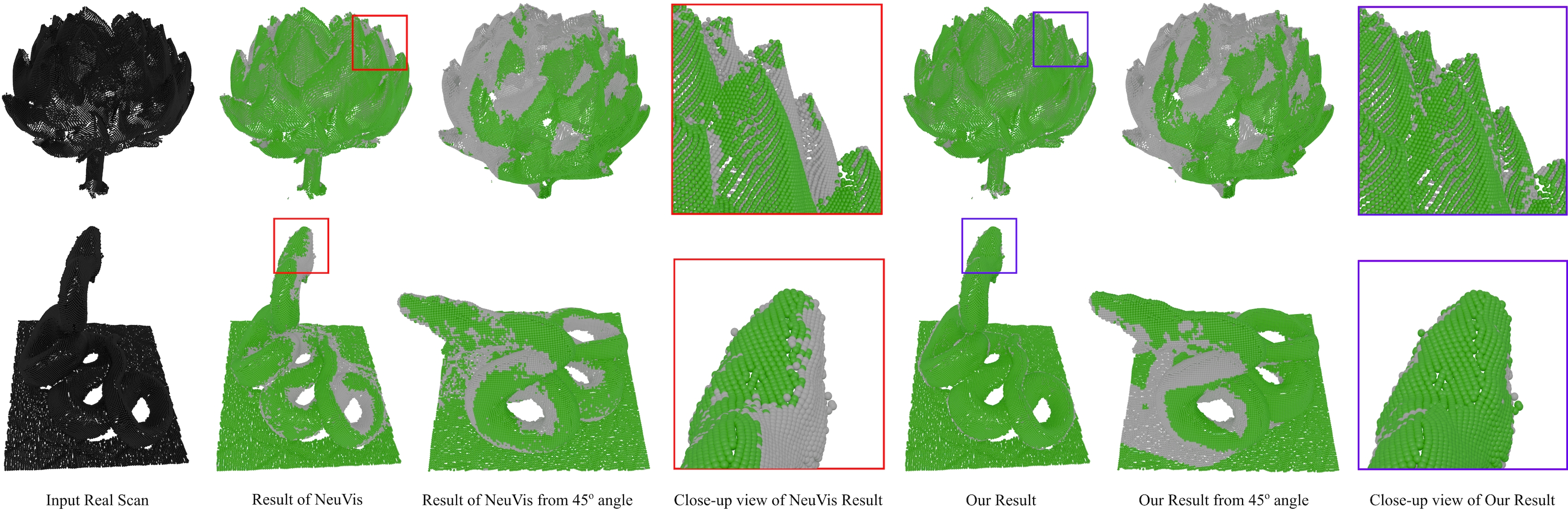}
    \caption{Qualitative comparison on real point clouds captured using an EinScan Pro HD scanner. Left to right: Input scan, NeuVis prediction, alternate view from $45^\circ$, {\scshape VisNet} prediction, and alternate view from $45^\circ$.} 
    % From left to right, we show the input scan, NeuVis predictions, NeuVis predictions from a $45^\circ$ alternative view and a corresponding close-up, followed by the same results for our {\scshape VisNet}. Compared with NeuVis, {\scshape VisNet} produces more spatially coherent visibility predictions around thin structures and sharp depth transitions, even when the input surfaces are only partially captured and contain holes caused by incomplete scanning.}
    \label{fig:newRealScan}
\end{figure}

\paragraph{Robustness to Input Noise and Real Scans}
We further evaluated robustness in real-world scenarios by simulating Kinect scans using Blensor \cite{gschwandtner2011blensor}. We generated scans with $0\%$, $0.5\%$, and $1\%$ noise levels (see Figure \ref{fig:real} for examples) across varying point cloud densities. {As shown in Table~\ref{tab:noise_acc}, {\scshape Visnet} consistently outperformed every alternative for noisy inputs.} For instance, the gain over NeuVis is 1.2\%, 1.1\%, 1.5\%,  and 1.6\% at densities of 2k, 8k, 16k, and 32k points, respectively; notably, maintaining this edge despite density fluctuation caused by overlapping scan views. More importantly, the advantage becomes more pronounced under stronger perturbations: at a 1\% noise level, {\scshape Visnet} outperforms NeuVis by 4.0\%, 2.8\%, 2.7\%, and 2.4\% across the four densities. We also evaluate both methods on raw point clouds scanned using an EinScan Pro HD scanner. As shown in Figure~\ref{fig:newRealScan}, these scans contain non-uniform sampling, missing regions, and complex self-occlusions that are not present in the synthetic training data. Compared with NeuVis, {\scshape VisNet} produces more spatially coherent visibility predictions. The alternative-view and close-up visualizations further show that {\scshape VisNet} better separates visible foreground surfaces from occluded geometry while reducing fragmented predictions. \textcolor{black}{As supplementary evidence, we further evaluated visibility prediction accuracy on Screened Poisson reconstructed surfaces, which serve as proxy ground truth in the absence of ground-truth geometry for the real scans. {\scshape VisNet} significantly outperformed NeuVis by achieving an average accuracy of $93.74\%$, an mIoU of $87.07\%$, and an F1-score of $91.97\%$ compared to \textcolor{black}{$83.11\%$, $70.95\%$, and $81.25\%$ for NeuVis, respectively.}}
% \textcolor{red}{For an additional quantitative analysis, we construct approximate visibility labels by estimating and orienting normals, applying Screened Poisson reconstruction, and ray-casting from the evaluation camera poses. Under this reconstruction-based reference, VisNet achieves an average accuracy of $93.74\%$, an mIoU of $87.07\%$, and an F1-score of $91.97\%$. These scores depend on the reconstructed geometry, whose errors and missing regions can affect the reference labels. We therefore interpret them as supplementary diagnostics, with the qualitative comparisons providing complementary evidence on the captured scans.} 
These results demonstrate that projective geometry-view fusion generalizes beyond synthetic input and remains robust under both simulated noise and real scanning artifacts.

\begin{figure}[t]
    \centering
    \includegraphics[width=\linewidth]{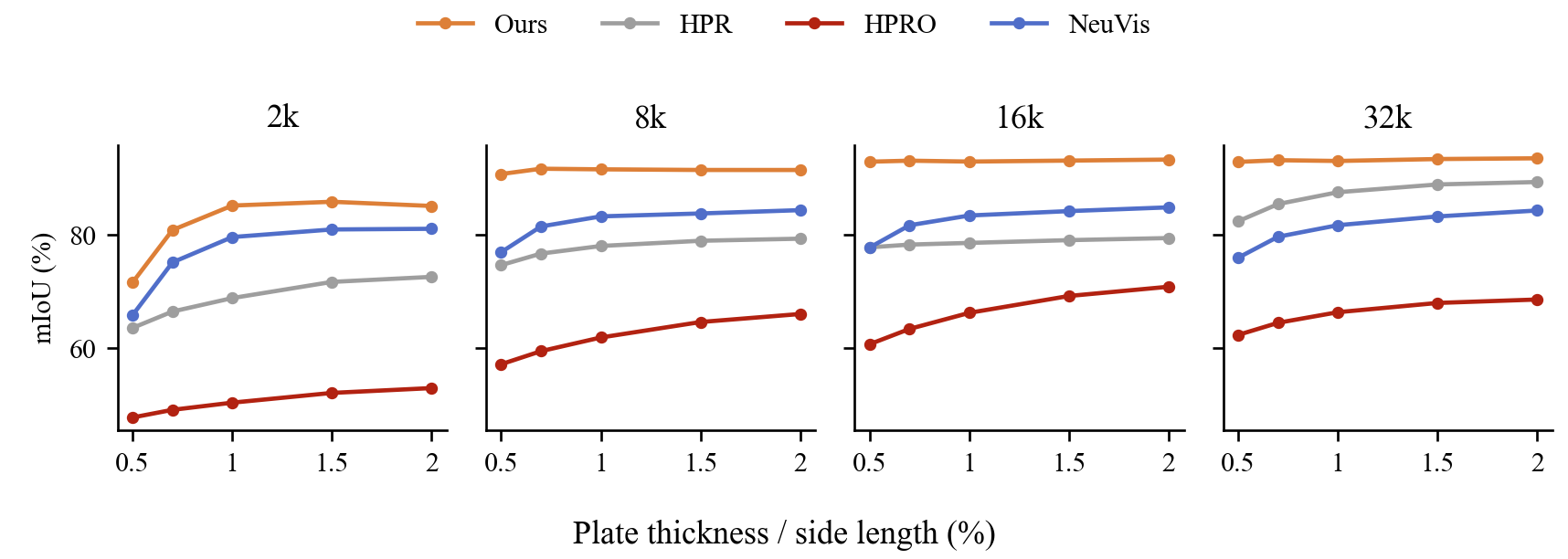}
    \caption{Mean mIoU on thin-plate assemblies across sampling densities. Thickness is expressed as a percentage of plate side length.}
    \label{fig:thin_comparison}
\end{figure}

\paragraph{Robustness to thin structures}
\textcolor{black}{While Figures~\ref{fig:shapenet_2k_32k}, \ref{fig:ooddatatest} and \ref{fig:visnet_ood_densities} already show qualitative results on a variety of thin structures, we further conduct a controlled evaluation using procedurally generated test objects. To this end, we procedurally generated a set of thin structures by fusing three thin plates with varying thickness (0.5\%, 0.7\%, 1\%, 1.5\%, and 2\% of the plate side length). For each thickness, we generated five independent layouts and evaluated each from 24 viewpoints using the same noise-free point samples, with densities ranging from 2k to 32k. As shown in Figure~\ref{fig:thin_comparison}, {\scshape VisNet} achieved the highest mean mIoU across all 20 thickness-density combinations. Even for the thinnest plates at 2k points, {\scshape VisNet} achieved an mIoU of 71.6\%, compared with 67.6\% for NeuVis, the strongest baseline in this setting. At 32k points, reducing thickness from 2\% to 0.5\% lowered {\scshape VisNet}'s mIoU by only 0.6 percentage points, compared with 2.2 points for NeuVis, 6.9 for HPR, and 6.3 for HPRO. These results show that {\scshape VisNet} predicts visibility more accurately than baselines, even at low input densities, while exhibiting substantially greater robustness to decreasing plate thickness at higher densities.}
% \textcolor{red}{
% We also evaluated how reliably VisNet predicts visibility as surfaces become thinner and sampling becomes sparser. We generated a synthetic dataset of fused three-plate assemblies with plate thicknesses of 0.5\%, 0.7\%, 1\%, 1.5\%, and 2\% of the plate side length. At each thickness, we generated five independent layouts and evaluated each from 24 viewpoints using the same noise-free point samples for all methods at 2k, 8k, 16k, and 32k points. As shown in Figure~\ref{fig:thin_comparison}, VisNet achieved the highest mean mIoU across all 20 combinations of thickness and density. Even on the thinnest plates at 2k points, VisNet achieved 71.6\% mIoU, compared with 67.6\% for NeuVis, the strongest baseline in this setting. At 32k points, reducing thickness from 2\% to 0.5\% lowered VisNet's mIoU by only 0.6 percentage points, compared with drops of 2.2 points for NeuVis, 6.9 for HPR, and 6.3 for HPRO. These results show that VisNet predicts visibility on thin structures more accurately than the baselines even at 2k points, and that its predictions at 32k points are less sensitive to plate thickness.}

\begin{table}[t]
\caption{Accuracy drop under camera calibration errors (percentage points). $R$ denotes the object radius.}
\label{tab:camera}
\centering\footnotesize
\setlength{\tabcolsep}{3pt}
\renewcommand{\arraystretch}{1.1}
\begin{tabular}{l|cccc}
\rowcolor{headergray}
\textbf{Perturbation} & \textbf{2k} & \textbf{8k} & \textbf{16k} & \textbf{32k} \\
\midrule
Rotation $5^\circ$ & 0.051 & 0.151 & 0.076 & 0.078 \\
Position $5\%R$ & 0.233 & 0.200 & 0.203 & 0.396 \\
Focal length $-10\%$ & 0.023 & -0.005 & 0.008 & 0.018 \\
Focal length $+10\%$ & 0.015 & 0.032 & 0.011 & 0.012 \\
\bottomrule
\end{tabular}
\end{table}

\paragraph{Camera calibration}
Finally, we also tested {\scshape VisNet}'s robustness to errors in camera rotation, position, and focal length. For each density, we perturbed the cameras and recomputed the camera-dependent inputs and graph using the original visibility labels. Rotation and position results were averaged over five perturbation seeds. As shown in Table~\ref{tab:camera}, a $5^\circ$ rotation reduced accuracy by at most 0.151 percentage points, while a position error of 5\% of the object radius caused a maximum drop of 0.396 points. Scaling both focal lengths by $\pm10\%$ changed accuracy by at most 0.032 points. These results show that {\scshape VisNet} maintains stable visibility predictions under the calibration errors, with accuracy drops below 0.4 percentage points across all four densities.

% \textcolor{red}{We further evaluate robustness on real-world scans by using the blensor (cite the paper) under clean different noise levels, as shown in Table~\ref{tab:noise_acc}. VisNet consistently achieves the best accuracy across all point densities and noise settings. Under clean inputs, VisNet improves over NeuVis by 1.2\%, 1.1\%, 1.5\%, and 1.6\% at 2k, 8k, 16k, and 32k points, respectively. More importantly, the advantage becomes more pronounced under stronger perturbations. At the 1\% noise level, VisNet outperforms NeuVis by 4.0\%, 2.8\%, 2.7\%, and 2.4\% across the four densities. These results show that the proposed geometry-view fusion remains reliable under noisy real-world inputs.}

%Finally, we also applied our method to real scans from \cite{} and LiDAR scans; see Figures \ref{fig:real} and \ref{fig:lidar}.

% \maks{How well does the method generalize to non-uniform sampling (especially in real-world data)? I would highlight this strongly.}

\subsection{Performance and Applications}

% \begin{figure}
% \centering
%     \includegraphics[width=\linewidth]{figure6.png}
%     \caption{Performance comparison of point cloud visibility methods across varying densities on out-of-distribution data. Our method demonstrates robust scalability and superior accuracy from 2k up to 128k points. \textcolor{blue}{WE DO NOT NEED THIS ANYMORE - WE HAVE A BIGGER COMPARISON}}
%     \label{fig:density}
% \end{figure}

\paragraph{Scalability and Efficiency}
\textcolor{black}{Despite being trained only on inputs up to 32k points, {\scshape VisNet} scales well to higher input resolutions. Figure~\ref{fig:visnet_ood_densities} shows qualitative results on five out-of-distribution objects with input densities ranging from 2k to 256k points (up to eight times the maximum training input size).  Visibility accuracy remains above 97\% across all five examples, demonstrating robust generalization to input densities well beyond the training range.}
% \textcolor{red}{
% As shown in Figure~\ref{fig:density}, {\scshape VisNet} scales from 2k to 128k points without retraining, despite being trained only up to 32k. Figure~\ref{fig:visnet_ood_densities} shows results on additional objects across seven resolutions, from 2k to 256k points. At 256k, eight times the largest training input, visibility accuracy exceeds 97\% in all five examples, illustrating generalization to input densities beyond the training range.}

The computational scalability is attributed to two complementary design choices: the geometry branch is bounded by the octree depth rather than by $n$, while the view branch and cross-cue fusion perform local message passing over a projected neighborhood graph with $\mathcal{O}(nk)$ edges, where $k$ is the fixed neighborhood size, yielding an overall $\mathcal{O}(nk)$ computational complexity for graph processing after graph construction, with fixed feature widths and layer counts.
\begin{wrapfigure}{r}{0.65\linewidth}
    \centering
    \includegraphics[width=\linewidth]{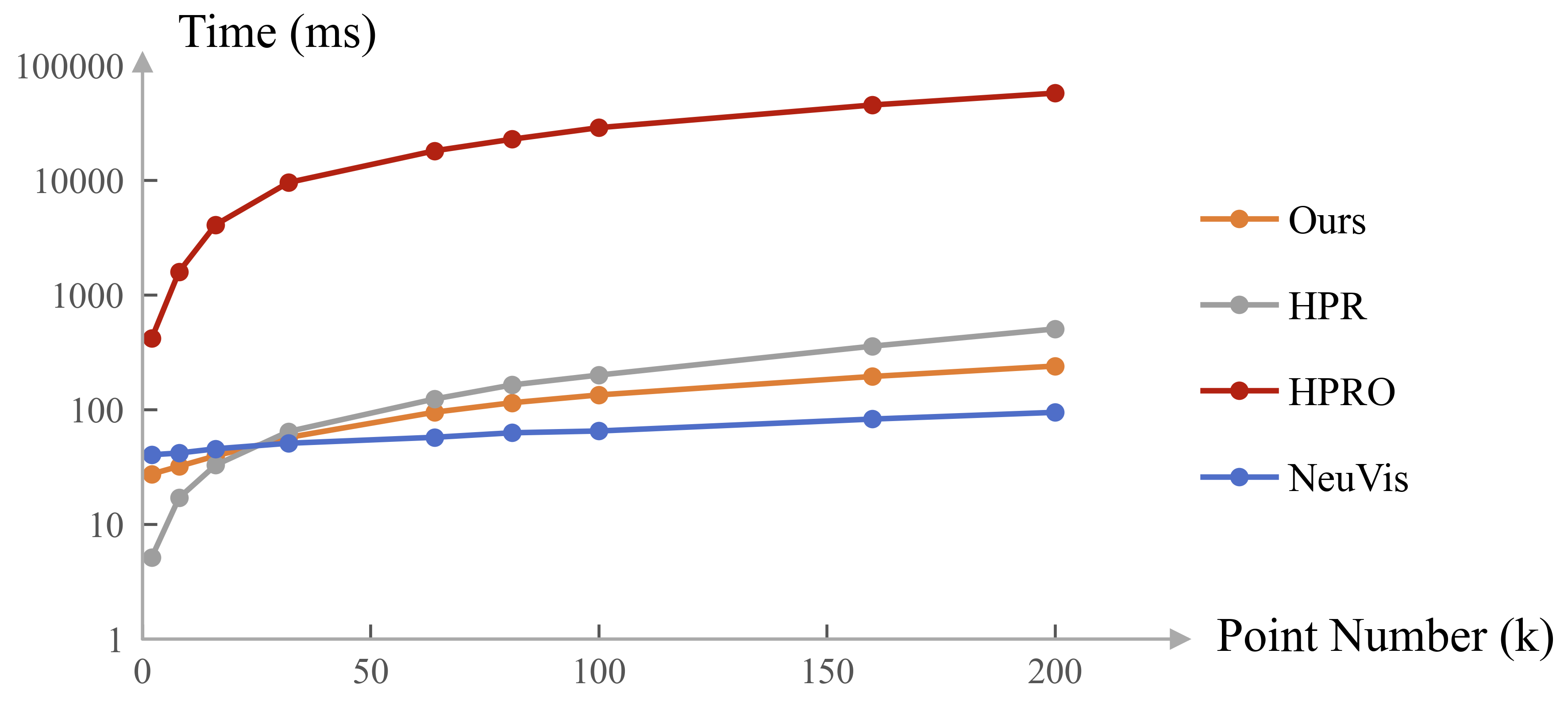}
    \caption{Runtime comparison.
    }
    % Efficiency comparison. {\scshape Visnet} achieves a favorable accuracy-efficiency trade-off, maintaining competitive inference time while consistently achieving the highest accuracy across varying point densities.}
    \label{fig:efficiency}
\end{wrapfigure}
Nearest-neighbor search, octree construction, and geometric feature extraction contribute additional costs to end-to-end inference. In contrast, HPR~\cite{Katz2007HiddenPointRemoval} and HPRO~\cite{katz2025hpro} rely on convex-hull computation, which remains time-consuming and sensitive to point density. As shown in Figure~\ref{fig:efficiency}, {\scshape Visnet} reaches 239~ms at 200k points, well beyond our 32k training regime, placing it in an interactive inference time regime alongside NeuVis~\cite{sa25} while achieving consistently higher accuracy across all densities.

\begin{figure}
    \centering
    \includegraphics[width=\linewidth]{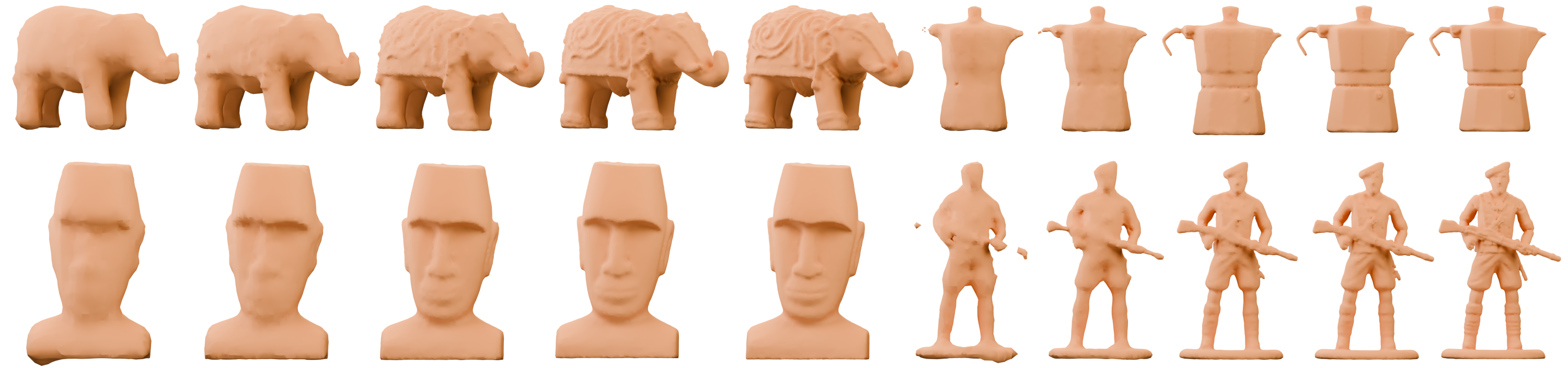}
    \caption{Surface reconstruction using visibility predictions from {\scshape VisNet}. For each object, input point counts increase from 1k to 2k, 8k, 16k, and 32k from left to right. Higher sampling densities enable finer geometric details and thin structures to be recovered.}
    \label{fig:reconstructionPic}
\end{figure}

\paragraph{Downstream Applications} Accurate point visibility prediction supports \textcolor{black}{many downstream applications including }
% best-view selection, 
view-dependent surface reconstruction, and shadow casting. Figure~\ref{fig:reconstructionPic} shows surface reconstruction results using visibility predictions from {\scshape VisNet} across input sizes ranging from 1k to 32k points, with finer geometric details
recovered as the sampling density increases. \textcolor{black}{We further compared our reconstruction results with those of NeuVis~\cite{sa25}. As shown in Table~\ref{tab:reconstruction}, under identical camera views (26 views per object) and using the same normal estimation procedure, Screened Poisson reconstruction of the meshes using {\scshape VisNet} consistently achieved lower Chamfer distances and higher F1-scores.} 
% \textcolor{red}{To evaluate how more accurate visibility predictions improve downstream surface reconstruction, we compare VisNet and NeuVis~\cite{sa25} using identical camera views (26 per object) and the same normal-estimation and Poisson reconstruction pipeline. VisNet yields lower Chamfer distance and higher surface F1 at all four densities (Table~\ref{tab:reconstruction}). At 32k points, the scaled Chamfer distance falls from 6.03 to 2.73 and surface F1 rises from 79.64\% to 81.99\%.}

\begin{figure}
    \centering
    \includegraphics[width=\linewidth]{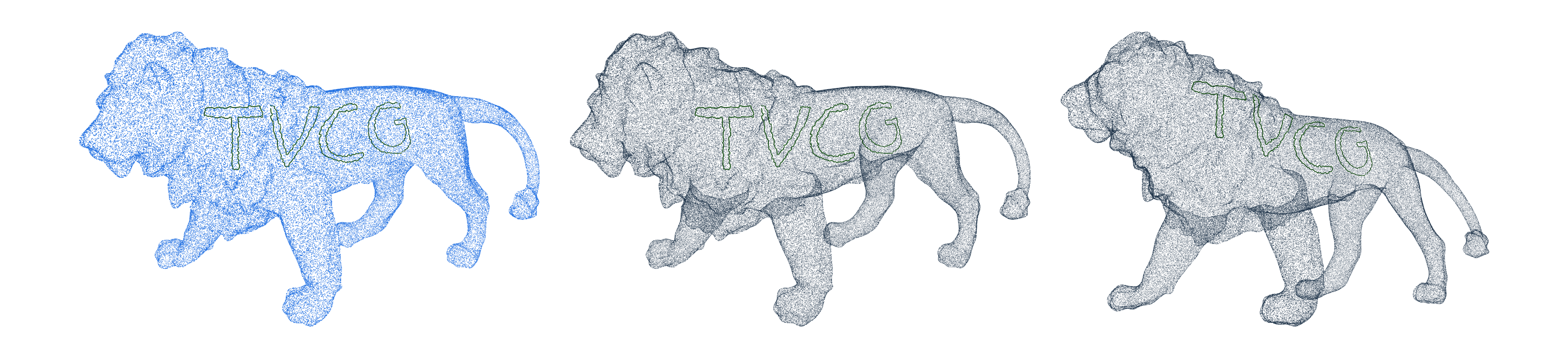}
    \caption{Sketch-based surface decoration: The user scribbles a 2D sketch on the view plane (left), which is mapped to visible points to decorate point clouds (3D views of the sketch are shown in the middle and right), ensuring the design follows the underlying 3D geometry.}
    \label{fig:application}
\end{figure}

We also demonstrate a 2D-to-3D annotation framework that maps user-drawn sketches onto a point cloud by associating each sketch sample with the nearest visible point in the projected view plane. As shown in Figure~\ref{fig:application}, this transfers the sketch onto the foreground surface without assigning annotations to occluded background geometry. Potential applications include marking incision paths on patient scans, annotating industrial feature lines, and stylizing point clouds.

\begin{table}[t]
\caption{Squared Chamfer distance ($10^{-3}$) and F1-score (\% using 0.01 object radii) for meshes reconstructed using visibility.}
% \caption{Surface reconstruction comparison based on visibility predictions. CD denotes squared Chamfer distance ($\times10^3$). F1 denotes surface F1-score (\%) at a threshold of 0.01 object radii.}
\label{tab:reconstruction}
\centering\footnotesize
  \resizebox{0.8\linewidth}{!}{%
\setlength{\tabcolsep}{3pt}
\renewcommand{\arraystretch}{1.1}
\begin{tabular}{l|cc|cc|cc|cc}
\rowcolor{headergray}
& \multicolumn{2}{c}{\textbf{2k}}
& \multicolumn{2}{c}{\textbf{8k}}
& \multicolumn{2}{c}{\textbf{16k}}
& \multicolumn{2}{c}{\textbf{32k}} \\
\rowcolor{headergray}
\textbf{Method}
& CD $\downarrow$ & F1 $\uparrow$
& CD $\downarrow$ & F1 $\uparrow$
& CD $\downarrow$ & F1 $\uparrow$
& CD $\downarrow$ & F1 $\uparrow$ \\
\midrule
NeuVis & 6.95 & 57.13 & 6.58 & 72.38 & 6.01 & 76.86 & 6.03 & 79.64 \\
\rowcolor{rowgray3}
\textbf{Ours}
& \textbf{3.93} & \textbf{59.52}
& \textbf{3.15} & \textbf{74.60}
& \textbf{2.86} & \textbf{79.09}
& \textbf{2.73} & \textbf{81.99} \\
\bottomrule
\end{tabular}
}
\end{table}

% \begin{figure*}[t]
%     \centering
%     \includegraphics[width=\textwidth]{ShapeNet64128k_latex.png}
%     \caption{ShapeNet inference at 64k and 128k on the same objects as Figure~\ref{fig:shapenet_2k_32k}, evaluated from a different viewpoint. Each row shows the input point cloud (black), predictions at 64k and 128k points (TP in green, FP in red, and FN in blue), and orbital views revealing errors on occluded surfaces. Prediction accuracy remains
%     consistently high and improves with increased sampling density.}
%     \label{fig:shapenet_64k_128k}
% \end{figure*}

\section{Conclusion}
We presented {\scshape VisNet}, a framework for per-point visibility prediction based on \textit{projective geometry-view fusion}. Its central design is a projected neighborhood graph that makes projection-induced point interactions explicit, allowing the view branch to learn view-specific representations of potential occlusion. The cross-cue fusion module integrates these representations with 3D geometric context via pointwise cross-cue interactions and neighborhood-level information exchange.
Extensive experiments demonstrate that {\scshape Visnet} substantially outperforms traditional geometric heuristics (HPR/HPRO) and state-of-the-art learning-based baselines \cite{sa25}, especially on challenging sparse inputs, noisy real-world scans, and out-of-distribution shapes.

\noindent\textbf{Limitations \& Future Work:}  {Despite its improved performance, {\scshape Visnet} offers several avenues for future research. While our current model combines 3D geometric context with view-specific representations, incorporating additional inputs such as point color, texture, or semantic information could provide valuable cues for semantics and continuity. And, while {\scshape Visnet} performs well under a given static configuration, ensuring temporal consistency across dynamic walk-through scenarios remains an open challenge.}  \textcolor{black}{Finally, as can be imagined, closely spaced surfaces remain difficult to distinguish when sampling is sparse (see Figure~\ref{fig:thin_comparison}), and require further investigation. }

\section*{Acknowledgments}
Parts of this work were supported by the ANR JCJC project
SketchMAD (ANR-23-CE33-0009),  ERC Consolidator
Grant 101087347 (VEGA), the Institut Carnot TSN, as well as
gifts from Ansys Inc. and Adobe Research.
\bibliographystyle{IEEEtran}
\bibliography{TVCG}

% \newpage

% \section{Biography Section}
% If you have an EPS/PDF photo (graphicx package needed), extra braces are
%  needed around the contents of the optional argument to biography to prevent
%  the LaTeX parser from getting confused when it sees the complicated
%  $\backslash${\tt{includegraphics}} command within an optional argument. (You can create
%  your own custom macro containing the $\backslash${\tt{includegraphics}} command to make things
%  simpler here.)
 
% \vspace{11pt}

% \bf{If you include a photo:}\vspace{-33pt}
% \begin{IEEEbiography}[{\includegraphics[width=1in,height=1.25in,clip,keepaspectratio]{fig1}}]{Michael Shell}
% Use $\backslash${\tt{begin\{IEEEbiography\}}} and then for the 1st argument use $\backslash${\tt{includegraphics}} to declare and link the author photo.
% Use the author name as the 3rd argument followed by the biography text.
% \end{IEEEbiography}

% \vspace{11pt}

% \bf{If you will not include a photo:}\vspace{-33pt}
% \begin{IEEEbiographynophoto}{John Doe}
% Use $\backslash${\tt{begin\{IEEEbiographynophoto\}}} and the author name as the argument followed by the biography text.
% \end{IEEEbiographynophoto}

\vfill

\end{document}